\PassOptionsToPackage{table}{xcolor}
\documentclass[lettersize,journal]{IEEEtran}
\pdfoutput=1
\usepackage{amsmath,amssymb}
\usepackage{placeins}
\usepackage{afterpage}
\usepackage{tikz}
\usetikzlibrary{positioning,arrows.meta,fit,calc}
\usepackage{amsmath,amsfonts}
\usepackage{algorithmic}
\usepackage{algorithm}
\usepackage{array}
\usepackage{textcomp}
\usepackage{stfloats}
\usepackage{url}
\usepackage{verbatim}
\usepackage{graphicx}
\usepackage{cite}
\newtheorem{theorem}{Theorem}
\newtheorem{proposition}[theorem]{Proposition}

\usepackage{comment}

\usepackage{algorithm}
\usepackage{algorithmic}

\usepackage{tikz}
\usepackage{amsmath,amssymb}
\usepackage{color}
\usepackage{paralist}
\usepackage{xcolor} 
\usepackage{multirow} 
\usepackage{multicol} 
\usepackage{arydshln}
\usepackage{verbatim}
\usepackage{arydshln}
\usepackage{mathtools}
\usepackage{verbatim}
\usepackage{enumitem}
\usepackage{enumerate}
\usepackage{comment}
\usepackage{makecell}

\usepackage{tabularx}

\usepackage{booktabs}

\usepackage{comment}
\usepackage{paralist}
\usepackage{bbding}

\usepackage{colortbl}
\usepackage{xcolor}
\usepackage{wrapfig}

\definecolor{Gray}{gray}{0.9}
\newsavebox\CBox

\usepackage{colortbl}
\usepackage{xcolor}
\definecolor{Gray}{gray}{0.9}

\providecommand{\method}{CaliPath}
\providecommand{\best}[1]{\textbf{#1}}
\providecommand{\second}[1]{\underline{#1}}
\providecommand{\na}{--}

\definecolor{oursbg}{RGB}{226,237,250}
\providecommand{\oursrow}{\tikz[overlay, baseline=0pt]{\fill[oursbg, rounded corners=3.4pt] (-\tabcolsep+0.6pt,-2.0pt) rectangle (\linewidth-\tabcolsep-0.6pt,7.0pt);}}

\newcolumntype{Y}{>{\centering\arraybackslash}X}
\providecommand{\evalsplit}{test split}

\begin{document}

\title{CaliPath: Causally Calibrated Shared and Routed Pathways for Continual Learning}

\author{QiHe~Liu, Haoxiang~Zhang, YongCheng~Zhong, Fei~Ye, Adrian~G.~Bors,~\IEEEmembership{Senior Member,~IEEE,} JingLing~Sun, Rongyao~Hu, ShiJie~Zhou,~\IEEEmembership{Member,~IEEE,} and~Jiguo~Yu,~\IEEEmembership{Fellow,~IEEE}%
\thanks{Q. Liu, H. Zhang, Y. Zhong, F. Ye, J. Sun, R. Hu, S. Zhou, and J. Yu are with the University of Electronic Science and Technology of China, Chengdu, China (e-mail: qiheliu@uestc.edu.cn; 202622330503@std.uestc.edu.cn; 202422090410@std.uestc.edu.cn; feiye@uestc.edu.cn; jlsun@uestc.edu.cn; ryhu@uestc.edu.cn; sjzhou@uestc.edu.cn; jiguoyu17@uestc.edu.cn).}%
\thanks{A. G. Bors is with the University of York, York, U.K. (e-mail: adrian.bors@york.ac.uk).}%
\thanks{(\emph{Corresponding author: Fei Ye.})}}

\markboth{}%
{Liu \MakeLowercase{\textit{et al.}}: CaliPath: Causally Calibrated Shared and Routed Pathways for Continual Learning}

\maketitle

\begin{abstract}
Continual visual recognition must accommodate domain shifts and recurring class groups while retaining knowledge across heterogeneous feature spaces. We propose CaliPath (Causally Calibrated Shared and Routed Pathways), which integrates frozen statistical memory, a continually updated shared pathway, low-rank banks, and local experts. Its causal invariant knowledge calibration (CIKC) enforces consistency of class-discriminative coordinates under background swaps, then projects paired-intervention second moments off the span of background-randomized class means to calibrate covariances and align a classifier using synthetic features. We establish zero covariance inflation and Fisher-ratio preservation within the protected subspace, and enable exact statistical classifier evaluation through Woodbury identities. At inference, the frozen reference supplies bank probability masses for normalized, reliability-dependent memory fusion. Local experts refine within-group conditionals while exactly preserving fused group marginals under disjoint class ownership. With a small labeled calibration memory that only selects and scales the readout, CaliPath produces globally normalized predictions for individual images without replaying images in training or requiring task, domain, or group identifiers. With all baselines rerun under the same strict per-query protocol, CaliPath achieves the highest accuracy across seven continual streams, leads the 790-class seven-domain sequence by \(11\) percentage points, and surpasses the best baseline's worst-group accuracy on background-confounded CUB by \(17\) percentage points.
\end{abstract}


\section{Introduction}
\label{sec:introduction}

\IEEEPARstart{V}{isual} recognition systems deployed over extended periods
must accommodate changes in both the concepts they encounter and the
conditions under which those concepts are observed. New categories may
arrive from unfamiliar domains, while previously encountered class groups
may recur with different backgrounds, styles, or acquisition conditions.
Continual learning addresses this evolving setting, in which adapting to
incoming observations can degrade recognition of earlier concepts through
catastrophic forgetting~\cite{Wang2024CLSurvey}. The challenge becomes more
pronounced when past images cannot be replayed and inference must
proceed without task or domain identifiers. Under these conditions, a
learner must classify each image independently over all seen classes,
requiring both effective adaptation and a coherent global decision rule.

\providecommand{\method}{CaliPath}
\providecommand{\evalsplit}{test split}
\begin{figure}[!t]
\centering
\includegraphics[width=\columnwidth]{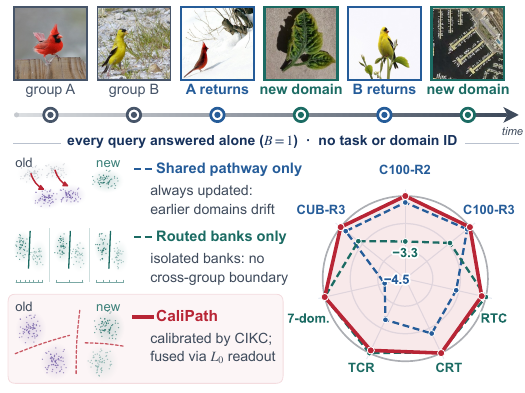}
\setlength{\abovecaptionskip}{-13pt}
\caption{One stream, two demands. Top: class groups return under shifted appearance while new domains keep arriving, and every query is answered alone ($B=1$) with no task or domain identifier. Bottom: a shared pathway alone lets new domains push earlier ones away; routed banks alone keep each group in its own subspace, with no boundary across groups and scores on unequal scales; \method{} calibrates both with CIKC and fuses them through the probability-conserving $L_0$ readout. Radar: gap to the best structure on seven streams (rings 0, $-2$, $-4$\,pp; development split).}
\label{fig:teaser}
\vspace{-18pt}
\end{figure}

Large-scale pre-training provides a strong starting point for continual
visual recognition. Rather than learning every representation from
scratch, a learner can reuse transferable features and adapt a relatively
small set of parameters. Prompt-based methods such as L2P exploit a
learnable prompt pool to adapt pretrained models~\cite{LearningPrompt},
whereas RanPAC highlights the value of random feature expansion and
accumulated class statistics~\cite{Ranpac}. Other approaches combine
pretrained knowledge with adaptable representations. APER aggregates
pretrained and adapted embeddings~\cite{Revisiting}. EASE expands
task-specific adapter subspaces and complements historical prototypes in
the expanded representation~\cite{Zhou2024EASE}, and SEMA employs adaptive
module expansion and learned routing for adapter reuse and
composition~\cite{SEMA}. These developments establish complementary
representations, statistical memory, and modular adaptation as useful
building blocks. Their integration under recurring class groups and
strict identifier-free inference, however, creates several coupled
design requirements.

The first requirement is to reconcile knowledge sharing with preservation
of historical feature spaces. A shared adaptive pathway can learn
discriminative structure across successive episodes, but updating that
pathway also changes the inputs supplied to historical classifiers and
stored class statistics, so freezing classifier parameters alone does
not preserve their behavior. Separate modules stabilize inactive feature
spaces, but each learns from a smaller part of the stream. A continual
learner should keep shared adaptation while controlling which local
representations may change.

The second requirement concerns global comparability. Statistical
classifiers and local experts operating in different feature spaces need
not produce scores with comparable scales or offsets. A confident local
prediction ranks the expert's own classes but does not establish that the
input belongs to its group, so competent experts alone do not suffice when
all seen classes compete without a group identifier. Combining them requires a
common reference for allocating probability across groups and a separate
mechanism for refining predictions within each group.

The third requirement is to suppress sensitivity to nuisance variation
without indiscriminately restricting discriminative adaptation.
Prediction distillation can constrain historical outputs or transfer
behavior between models, as illustrated by Learning without
Forgetting~\cite{Lwf} and knowledge distillation~\cite{Distilling_nets}.
Prediction agreement, however, does not identify which feature directions
respond to background or appearance, and penalizing variation across
augmented views also affects directions that distinguish classes. This motivates a calibration mechanism that
uses controlled within-object interventions while explicitly protecting
the class-discriminative subspace: invariance is required only along the
discriminative coordinates during training, and the remaining directions
are calibrated after training.

To address these requirements, we propose \emph{CaliPath} (Causally
Calibrated Shared and Routed Pathways), an extension of our conference
version AEMM~\cite{LMSRR}. The framework combines a frozen statistical reference,
shared and routed parameter memories, and local experts through causal
invariant knowledge calibration (CIKC) and a probability-conserving
global readout. Its central design is to assign distinct roles to
transferable statistical knowledge, continually shared adaptation, and
group-specific discrimination, then connect their predictions through
explicitly normalized probabilities (Fig.~\ref{fig:teaser}).

The frozen statistical memory, denoted by $L_0$, accumulates class
statistics in a fixed pretrained feature space and uses regularized
discriminant analysis (RDA) to provide a global reference distribution.
A shared pathway continuously updates lightweight adapters to learn
across episodes. In parallel, routed banks isolate group-specific
adaptation through gated low-rank residuals on a common module that is
frozen once multiple banks are present. Only the active bank is updated,
so inactive banks keep their feature functions exactly. Local experts use low-rank
adaptation~\cite{Hu2021LoRA} to provide an additional within-group
statistical perspective. Banks follow class ownership and an
episode-level routing decision creates or reuses experts, while test-time
prediction remains global rather than depending on an externally selected expert.

CIKC acts at two points of an episode. During training, each image is
paired with a view in which its low-attention patches are swapped for
another image's background, and the features of the swapped view must
keep the class-discriminative coordinates of the original image.
Restricting the invariance to these coordinates leaves the remaining
feature directions free to adapt. After training, with the
representation fixed, CIKC estimates a second-moment matrix from paired
interventions on the same objects, projects it onto the orthogonal
complement of the subspace spanned by background-randomized class means,
and normalizes it by its effective rank. The resulting operator is used
in two complementary ways. Causal-RDA adds it to class covariance
estimates, reducing the influence of intervention-sensitive components
in the Mahalanobis metric. Causal classifier alignment trains a global
head on balanced synthetic features and their projected perturbations.

The global readout addresses the remaining mismatch between memory
spaces. In its hierarchical form, the frozen reference determines bank
probability masses, while calibrated bank classifiers determine
within-bank conditional probabilities. These predictions are combined
with the shared head and shared RDA through normalized logarithmic
fusion, whose sample-dependent weights reflect prediction-margin
stability under prescribed intervention views. Local experts then refine
the conditional distribution within each group while preserving the
group's probability mass in the fused distribution. Under disjoint class
ownership, this construction guarantees normalization and exact group
marginal conservation, allowing local specialization without transferring
probability mass between groups.

No past image is replayed for training: a small labeled calibration
memory, disjoint from the test data, only selects and scales the readout,
and each test image is classified alone, without identifiers or other test
images.

The contributions of this work are fourfold:
\begin{itemize}
    \item We develop a continual recognition framework that integrates
    frozen statistical memory, a continually adapted shared pathway,
    isolated routed banks, and local low-rank experts. The architecture
    combines cross-episode sharing with invariant inactive-bank feature
    functions under explicitly frozen states, while coordinating bank
    and expert allocation across new arrivals and class-group revisits.
    \item We formulate CIKC as a two-stage mechanism: an invariance
    constraint restricted to the observed class-signal subspace during
    training, and an episode-end calibration based on paired intervention
    moments projected away from background-randomized class-mean
    differences. We establish its signal-subspace preservation property,
    derive exact covariance-based evaluation using Woodbury identities,
    and apply the calibrated geometry to statistical classification and
    synthetic-feature classifier alignment.
    \item We introduce a normalized global readout that combines
    reference-based bank probabilities, intervention-dependent fusion,
    and group-marginal-preserving expert injection. The formulation
    separates across-group probability allocation from within-group
    refinement and supports independent, identifier-free predictions
    over all seen classes.
    \item Under a strict per-query protocol without identifiers, we
    re-run thirteen pre-trained continual learners on seven streams.
    \method{} is the most accurate on all of them, leads the seven-domain
    sequence by $11.1$~pp and the worst group of a background-confounded
    benchmark by $16.9$~pp, and ablations show that both pathways, both
    CIKC stages and the calibrated readout are needed.
\end{itemize}
AEMM~\cite{LMSRR} pairs an invariant and an evolved ViT representation,
fuses them with learned attention weights, adds one expert per task, and
keeps the experts consistent through prediction and feature distillation.
This paper replaces each part: complementary memories ($L_0$, a shared
pathway, routed banks that serve recurring class groups, and experts
allocated per episode) take the place of the dual backbone; CIKC replaces
distillation with intervention-based invariance and covariance
calibration; a probability-conserving readout replaces the learned fusion
weights; and the evaluation adds recurring class groups, a
background-confounded benchmark and the strict per-query protocol.

\section{Related Work}
\label{relatedWork}

\subsection{Continual Learning}
Continual learning (CL) acquires knowledge from a sequence of tasks while
preserving earlier capabilities~\cite{LifelongTeacherStudent,LifelongDynamicTS,LifelongVAEGAN,CVA}. Rehearsal-based
methods~\cite{RainbowMemory, Gdumb, CLSER} replay stored or generated
samples; they need a memory buffer and lose effectiveness when the stored
samples no longer represent shifted domains. Regularization-based
methods~\cite{EWC, Riemannian, mirzadeh2020understanding} constrain changes
in important parameters or features and trade plasticity for stability.
Architecture-based methods~\cite{Dytox, MetaVitCL} allocate task-specific
parameters or expand the network, which limits interference but adds cost
and leaves cross-task transfer unused. Most benchmarks present each class
once; class-incremental learning with repetition~\cite{Hemati2023Repetition}
lets classes reappear, which rewards accumulating knowledge across visits.
Our class-revisit streams return each group under a shifted appearance.

Pre-trained models (PTMs) make continual learning far more
parameter-efficient. Prompt-based
approaches~\cite{LearningPrompt, Dualprompt, Dap-cl, CODAPrompt} freeze the
transformer and optimize prompt tokens, with null-space prompt
tuning~\cite{Zhang2026VPTNSP2} adding importance-aware orthogonal
regularization; yet their representation remains bounded by the frozen
backbone, limiting plasticity on heterogeneous domains. SEMA~\cite{SEMA}
and InfLoRA~\cite{InfLoRA} add expandable or parameter-efficient modules, whose stability--plasticity trade-off has been analyzed with neural tangent kernels~\cite{Liu2026PEFTNTK}, and
RanPAC~\cite{Ranpac} expands frozen features with random projections and
accumulated class statistics. Statistical classifiers on frozen features are strong in this setting:
SimpleCIL~\cite{Revisiting} uses class prototypes, RanPAC decorrelates
randomly projected features, and FeCAM~\cite{FeCAM} scores class-wise
Mahalanobis distances under shrunk covariances. \method{} keeps such a
memory, $L_0$, as a fixed global reference and calibrates the covariances
causally, so that intervention-sensitive directions do not dominate the
metric. Most of these methods still
rely on a single adapted representation, which must both preserve
historical knowledge and adapt to emerging domains. In contrast, CaliPath keeps a
continually shared pathway for cross-group discrimination alongside routed
banks whose feature functions stay fixed while they are inactive, so that
transferable adaptation and zero drift of earlier groups coexist.

\subsection{Multi-Domain Continual Learning}
Multi-Domain Continual Learning (MDCL) lets the input distribution change from task to task, with large visual and semantic gaps between domains.

The MTIL benchmark~\cite{ZSCL} chains tasks drawn
from different visual domains, so a model must adapt to each new domain
while keeping what it learned on the earlier ones.

Existing methods have attempted to address domain shifts through prompt
learning, expert routing, or vision-language pre-training. For example,
prompt-based methods such as DAP~\cite{Dap-cl} and CODA-Prompt~\cite{CODAPrompt} introduce adaptive prompts to capture domain-specific
information. Vision-language approaches such as StarPrompt~\cite{StarPrompt},
MoE-Adapters~\cite{MoE}, and PROOF~\cite{Zhou2025PROOF} (which expands and fuses
task-specific projections atop frozen encoders) exploit large-scale
semantic knowledge for cross-domain generalization. Expansion methods also differ in how they choose experts: SEMA routes
each sample through a learned mixture of adapters, EASE~\cite{Zhou2024EASE}
concatenates the subspaces of all task adapters, and LEAR~\cite{LEAR}
selects an expert from the statistics of a whole test batch, which reveals
the domain of the batch. \method{} instead weights its memories per query, without a domain
identifier.

\subsection{Representation Adaptation and Knowledge Preservation}
Updating the feature extractor helps new tasks but moves the
representations that earlier tasks rely on, whereas freezing it limits
adaptation. Feature alignment and distillation~\cite{Lwf, Distilling_nets}
ease this conflict by matching predictions or constraining selected
parameters, yet similar predictions can arise from different feature
distributions, so prediction-level consistency does not guarantee
representation-level stability. Recent work constrains updates via
flatness-aware orthogonal gradient projection~\cite{Yang2025FlatnessOGP} or
null-space prompt regularization~\cite{Zhang2026VPTNSP2}, while dual
continual bias adaptors~\cite{Wang2026DualCBA} correct classifier bias with
bi-level optimization and incremental batch normalization. Yet parameter
constraints alone do not separate background nuisance from class signal,
and batch-normalized adaptation departs from strict single-image inference.

CIKC acts on feature geometry instead: it constrains only
class-discriminative coordinates during training and calibrates classifiers
away from intervention-sensitive directions after each episode, without
test-batch statistics.

\subsection{Spurious Correlations and Calibrated Prediction}
A classifier trained where the background co-varies with the class can
learn the background instead of the object~\cite{Xiao2021Noise}, and its
average accuracy hides the failure on the groups where the correlation
breaks. Group distributionally robust optimization~\cite{Sagawa2020GroupDRO}
therefore reports and optimizes the worst-group accuracy, and invariant
risk minimization~\cite{arjovsky2019invariant} seeks features whose relation
to the label is stable across environments; both need environment or group
labels during training. CIKC instead intervenes on the same objects, which
needs no group labels, restricts the training-stage invariance to the
class-signal subspace, and calibrates only the directions outside it.
Fusing several memories also needs comparable probabilities: modern
networks are often over-confident, and temperature scaling on held-out
data~\cite{Guo2017Calibration} is a simple remedy. \method{} calibrates every
head and bank this way before fusion and reports the calibration error of
the fused readout (Section~\ref{sec:exp_readout}).

\section{Methodology}
\label{sec:method}

\subsection{Problem Formulation and Overview}
\label{sec:problem}

\begin{figure*}[!t]
\centering
\includegraphics[width=0.99\textwidth]{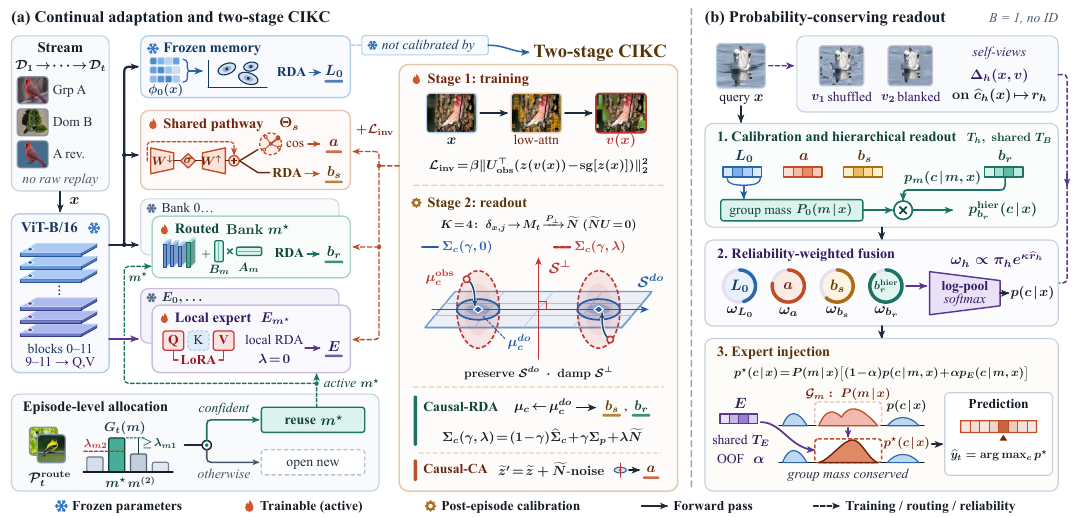}
\vspace{-6pt}
\caption{Overview of \method{}. (a) Continual adaptation and two-stage CIKC. A frozen ViT-B/16 feeds four modules, each ending in a readout head: the frozen statistical memory $L_0$, which CIKC leaves untouched; a shared pathway updated in every episode (cosine head $a$, RDA head $b_s$); routed banks, of which only the active bank $m^\star$ is trained ($b_r$); and LoRA experts on the query and value projections of blocks 9--11 ($E$). A training-only allocation reuses the most confident group or opens a new one. CIKC acts twice: during training, $\mathcal L_{\mathrm{inv}}$ ties the class-signal coordinates of each image to those of its background swap; with the weights fixed, paired intervention moments projected off $\mathcal S^{do}$ give $\widetilde N$, which widens the class covariances of $b_s$ and $b_r$ only along $\mathcal S^{\perp}$ (Causal-RDA) and perturbs synthetic features for $a$ (Causal-CA). (b) Readout of one query at a time ($B=1$) without identifiers: (1) calibrated heads, with group masses $P_0(m\mid x)$ from $L_0$ weighting the bank conditionals; (2) log-pool fusion weighted by each head's reliability on the query's own views; (3) expert refinement inside each group that keeps the group mass, followed by the arg max of $p^\star$.}
\label{fig:arch}
\vspace{-10pt}
\end{figure*}

We consider a sequence of labeled episodes
$\{\mathcal D_t\}_{t=1}^{T}$, where episode $t$ contains classes
$\mathcal C_t$ and the set of classes observed up to that episode is
$\mathcal Y_t=\bigcup_{u=1}^{t}\mathcal C_u$. An episode may introduce
new classes or revisit previously observed classes under a different
appearance distribution. At stage $t$, the learner uses a fitting split
$\mathcal D_t^{\mathrm{fit}}$ and a disjoint labeled calibration split
$\mathcal A_t$. Neither split contains test examples. Fitting images update parameters
only in their own episode. Persistent memory consists of model parameters,
class statistics, calibration parameters, and a calibration memory that
accumulates half of every $\mathcal A_t$. The calibration memory never
updates the representation; it serves gradient-free selection (shrinkage,
intervention strength, injection weight) and the scalar readout fits
(temperatures, bank scales and offsets, fusion weights).

At inference, each image $x$ is processed independently and classified over
all seen classes:
\begin{equation}
\widehat y_t(x)
=\arg\max_{c\in\mathcal Y_t}p_t^{\star}(c\mid x).
\label{eq:global_prediction}
\end{equation}
No task, domain, or group identifier is supplied, and no statistics are
estimated from a test batch. Multiple deterministic views of the same
image, when used for reliability estimation, do not introduce information
from other test examples.

The framework combines three complementary forms of memory (Fig.~\ref{fig:arch}). A frozen
statistical memory, denoted by $L_0$, provides a common reference space.
Parameter memory contains a continually updated shared pathway and a bank
of selectively updated routed pathways. Local low-rank experts provide
additional discrimination within class groups. Causal invariant
knowledge calibration (CIKC) ties the discriminative coordinates of the
adapted spaces to background interventions during training and, after
each episode, calibrates the statistical classifiers and a
synthetic-feature classification head with the representations fixed. A
normalized global readout subsequently combines the memories and
injects expert knowledge without changing its group probability masses.

For the hierarchical readout, let
$\mathcal G_t=\{\mathcal G_{m,t}\}_{m=0}^{M_t-1}$ denote the class groups
associated with the routed banks. We require
\begin{equation}
\begin{aligned}
\mathcal Y_t=\bigsqcup\nolimits_{m=0}^{M_t-1}\mathcal G_{m,t},
\label{eq:group_partition}
\end{aligned}
\end{equation}
where $\bigsqcup$ denotes a disjoint union. Thus, every class has a unique
bank and expert owner, and a revisit brings back the classes of its
group. The probability identities below rest on this ownership. Group
metadata is
stored during training and is not an identifier provided for a test image.
We suppress the stage index when it is clear from context.

\subsection{Frozen Statistical Memory}
\label{sec:statistical_memory}

\subsubsection{Feature geometry and sufficient statistics}

Let $h_0^{(k)}(x)\in\mathbb R^D$ be the $k$-th selected token summary
of a frozen pretrained vision transformer~\cite{Vit}, normalized by its
final LayerNorm. The statistical memory uses a fixed concatenation,
\begin{equation}
\phi_0(x)=\operatorname{concat}
\bigl(h_0^{(1)}(x),\ldots,h_0^{(4)}(x)\bigr)
\in\mathbb R^{d_0},
\label{eq:frozen_features}
\end{equation}
\noindent where $d_0=4D$; in all experiments the four summaries are the CLS features of blocks 8, 9 and 11 and the mean patch token of block 11 (zero-based, $d_0=3072$). The selected summaries and their ordering remain unchanged throughout the
stream. For a generic feature map $z:\mathcal X\to\mathbb R^d$, the
memory of class $c$ consists of its count $n_c$, mean $\mu_c$, and
\emph{unnormalized} centered scatter $S_c$:
\begin{equation}
\begin{aligned}
&\mu_c=\frac{1}{n_c}\sum_{i:y_i=c}z(x_i),\\&
S_c=\sum_{i:y_i=c}
\bigl(z(x_i)-\mu_c\bigr)\bigl(z(x_i)-\mu_c\bigr)^{\top}.
\label{eq:class_statistics}
\end{aligned}
\end{equation}
Throughout this section, vectors are columns, $S_c$ denotes scatter, and
$\widehat\Sigma_c$ denotes covariance. Define
\begin{equation}
\begin{aligned}
&\widehat\Sigma_c=\frac{S_c}{\max(n_c-1,1)},\\&
\widehat\Sigma_{\mathrm{pool}}
=\frac{\sum_c S_c}{\max\{\sum_c(n_c-1),1\}}.
\label{eq:empirical_covariance}
\end{aligned}
\end{equation}
A singleton class has zero scatter. We regularize the pooled covariance
using oracle-approximating shrinkage (OAS)~\cite{OAS}, with shrinkage coefficient
$\rho_{\mathrm{OAS}}\in[0,1]$, and a positive numerical ridge:
\begin{equation}
\Sigma_p=(1-\rho_{\mathrm{OAS}})\widehat\Sigma_{\mathrm{pool}}
+\rho_{\mathrm{OAS}}
\frac{\operatorname{tr}(\widehat\Sigma_{\mathrm{pool}})}{d}I_d
+\varepsilon_{\mathrm{cov}}I_d,
\label{eq:pooled_covariance}
\end{equation}
\noindent where $\varepsilon_{\mathrm{cov}}>0$. Consequently, $\Sigma_p$ is positive definite even when the empirical
covariance is singular.

\subsubsection{Regularized discriminant analysis}

Regularized discriminant analysis (RDA)~\cite{Friedman1989RDA} interpolates between class-specific
and pooled covariance estimates:
\begin{equation}
\Sigma_c(\gamma)=(1-\gamma)\widehat\Sigma_c+\gamma\Sigma_p,
\qquad 0<\gamma\leq1.
\label{eq:rda_covariance}
\end{equation}
We use uniform class priors, giving the score
\begin{equation}
\begin{aligned}
s_c(z)&=-\frac12\Bigl[
(z-\mu_c)^{\top}\Sigma_c(\gamma)^{-1}(z-\mu_c)
\\&+\log\det\Sigma_c(\gamma)\Bigr].
\label{eq:rda_score}
\end{aligned}
\end{equation}
The common Gaussian normalization and prior constants are omitted.
Setting $\gamma=1$ gives a shared-covariance classifier; the unregularized
QDA endpoint $\gamma=0$ is admissible only when every class covariance is
positive definite. The implemented search uses positive values of
$\gamma$. Applying Eq.~\eqref{eq:rda_score} to $\phi_0(x)$ gives the
$L_0$ readout.

Class statistics are merged without retaining their underlying images.
For two summaries $(n,\mu,S)$ and $(n',\mu',S')$, let
$\delta=\mu'-\mu$. Their combined summary is
\begin{equation}
\begin{aligned}
n^+&=n+n',\qquad
\mu^+=\mu+\frac{n'}{n+n'}\delta,\\
S^+&=S+S'+\frac{nn'}{n+n'}\delta\delta^{\top}.
\end{aligned}
\label{eq:chan_merge}
\end{equation}
These identities are exact for observations expressed in the same feature
coordinates. Because $\phi_0$ is frozen, $L_0$ supports exact cumulative
moment updates.

\subsection{Shared and Routed Parameter Memory}
\label{sec:parameter_memory}

\subsubsection{Continually updated shared pathway}

The shared pathway keeps the pretrained transformer weights frozen and
adds a bottleneck adapter~\cite{AdaptFormer} to each block. Suppressing the token index and
the transformer's standard normalization operations, its update is
\begin{equation}
\begin{aligned}
r_\ell&=h_{\ell-1}
+\operatorname{Attn}_{\ell}(h_{\ell-1}),\\
h_\ell&=r_\ell+\operatorname{FFN}_{\ell}(r_\ell)
+s_{\mathrm{ad}}W_{\ell}^{\uparrow}
\sigma\bigl(W_{\ell}^{\downarrow}r_\ell\bigr),
\end{aligned}
\label{eq:shared_adapter}
\end{equation}
where $W_{\ell}^{\downarrow}\in\mathbb R^{b\times D}$,
$W_{\ell}^{\uparrow}\in\mathbb R^{D\times b}$,
$b=64$, and $s_{\mathrm{ad}}=0.1$. The up-projection is initialized to
zero. The resulting trainable adapter parameters $\Theta_s$ are updated
throughout the stream.

Let $z_s(x)\in\mathbb R^D$ denote the layer-normalized final CLS feature
of the shared pathway. A global cosine head has rows $w_c$, with normalized
similarity
\begin{equation}
u_c(x)=\frac{w_c^{\top}z_s(x)}{\|w_c\|_2\|z_s(x)\|_2}.
\label{eq:cosine_similarity}
\end{equation}
Norms are numerically lower-bounded when evaluating this expression. The
episode-specific classification loss, a class-masked CosFace
loss~\cite{CosFace}, uses only current class rows; for a pair $(x,y)$,
\begin{equation}
\mathcal L_{\mathrm{cls}}=-\log\frac{e^{s_0(u_y(x)-m_{\mathrm{cf}})}}
{e^{s_0(u_y(x)-m_{\mathrm{cf}})}+\sum_{c\in\mathcal C_t\setminus\{y\}}e^{s_0u_c(x)}},
\label{eq:masked_cosface}
\end{equation}
where $s_0=40$ and $m_{\mathrm{cf}}=0.1$. Class masking excludes absent
classes from this loss; the two terms below limit the drift of the
shared features.

Feature alignment and prototype orthogonality, as in
RSIAT~\cite{RSIAT}, further constrain the shared pathway. Let $z_s^{-}$ be
its frozen episode-start snapshot, $\mu_c^{-}$ the stored prototypes of
the classes $\mathcal Y_{t-1}$ seen before the episode, and $R_{\psi_t}$ a
small residual autoencoder that transports snapshot features into the
current space, $\hat z_s(x)=R_{\psi_t}(\operatorname{sg}[z_s^{-}(x)])$. For
a mini-batch $\mathcal B_t$,
\begin{equation}
\begin{aligned}
\mathcal L_{\mathrm{align}}
&=\frac{1}{|\mathcal B_t|D}\sum_{(x,y)\in\mathcal B_t}
\bigl\|z_s(x)-\hat z_s(x)\bigr\|_2^2,\\
\mathcal L_{\mathrm{orth}}
&=\frac{1}{|\mathcal B_t||\mathcal Y_{t-1}|}
\sum_{(x,y)\in\mathcal B_t}\sum_{c\in\mathcal Y_{t-1}}
\overline{R_{\psi_t}(\mu_c^{-})}^{\top}
\,\overline{\hat z_s(x)},\\
\mathcal L_s
&=\frac{1}{|\mathcal B_t|}\sum_{(x,y)\in\mathcal B_t}
\mathcal L_{\mathrm{cls}}(x,y)
+\beta_{\mathrm{al}}\mathcal L_{\mathrm{align}}
+\beta_{\mathrm{or}}\mathcal L_{\mathrm{orth}},
\end{aligned}
\label{eq:shared_objective}
\end{equation}
with $(\beta_{\mathrm{al}},\beta_{\mathrm{or}})=(1,0.4)$. Here
$\operatorname{sg}$ stops gradients and $\overline v=v/\|v\|_2$; both
terms vanish in the first episode. The alignment term holds the current
features near the transported snapshot, while the orthogonality term,
whose inputs are frozen, only shapes $R_{\psi_t}$. The autoencoder is an
auxiliary training module and is not part of the global readout.

At episode end, statistics of observed classes are merged using
Eq.~\eqref{eq:chan_merge}. For an absent class, its stored mean is
transported using feature changes observed on current fitting examples:
\begin{equation}
\begin{aligned}
d_i&=z_s^{+}(x_i)-z_s^{-}(x_i),\\
a_{ci}&=\frac{\exp\{-\|z_s^{-}(x_i)-\mu_c^{-}\|_2^2/(2h^2)\}}
{\sum_j\exp\{-\|z_s^{-}(x_j)-\mu_c^{-}\|_2^2/(2h^2)\}},\\
\mu_c^{+}&=\mu_c^{-}+\sum_i a_{ci}d_i,
\qquad S_c^{+}=S_c^{-},\quad n_c^{+}=n_c^{-}.
\end{aligned}
\label{eq:mean_transport}
\end{equation}
Here the kernel bandwidth is fixed at $h=4\sqrt D$. Each
absent class moves with the feature changes of the current examples
nearest to it, and its stored scatter is kept. The shared pathway yields a global head $a$ and an RDA readout $b_s$.

\subsubsection{Routed banks with isolated updates}

The routed pathway separates a common bottleneck module
$\mathcal A_{\mathrm{base},\ell}$ from bank-specific low-rank residuals.
Bank $0$ initially trains the common module. When a second bank is
created, the common module is frozen and evaluated deterministically for
the remainder of the stream. For a new bank $m\geq1$, define
\begin{align}
r_{m,\ell}&=h_{m,\ell-1}
+\operatorname{Attn}_{\ell}(h_{m,\ell-1}), \notag \\
r'_{m,\ell}&=r_{m,\ell}+
\operatorname{FFN}_{\ell}(r_{m,\ell}),\\
h_{m,\ell}&=r'_{m,\ell}
+\tanh(g_{m,\ell})\mathcal A_{\mathrm{base},\ell}(r'_{m,\ell})
+B_{m,\ell}A_{m,\ell}r'_{m,\ell}, \notag
\label{eq:routed_bank} 
\end{align}
where $A_{m,\ell}\in\mathbb R^{r_b\times D}$,
$B_{m,\ell}\in\mathbb R^{D\times r_b}$, $r_b=8$, and
$g_{m,\ell}\in\mathbb R$. We initialize $A_{m,\ell}$ randomly and set
$B_{m,\ell}=0$ and $g_{m,\ell}=0$. Thus a new bank initially implements
the frozen transformer, while its output factors and gates can receive
nonzero gradients. Initializing both low-rank factors to zero would
instead suppress their initial gradients.

After the common module has been frozen, a revisit to bank $0$ activates
an initially zero residual without gating away its previously learned
common module:
\begin{equation}
h_{0,\ell}=r'_{0,\ell}
+\mathcal A_{\mathrm{base},\ell}(r_{0,\ell})
+B_{0,\ell}A_{0,\ell}r_{0,\ell}.
\label{eq:bank_zero}
\end{equation}
For bank $0$ the common module and the residual read the attention
output $r_{0,\ell}$, as the shared adapter does in
Eq.~\eqref{eq:shared_adapter}. The placement is the same before and after
adding this residual, so its insertion preserves the existing forward
function.

Before a bank is first trained, its output geometry $z_m(x)\in\mathbb R^D$
is selected on calibration data from either the final CLS feature or the
mean of the last four CLS features, and this choice is then fixed for all
statistics and heads of that bank. Only the selected bank's parameters and local training head are updated,
using the masked classification loss. Inactive banks retain their
parameters, buffers, feature geometry, and local statistical readouts,
and all stochastic layers are disabled during their evaluation. Under
these conditions, for every inactive bank $m$,
\begin{equation}
z_m^{(t)}(x)=z_m^{(t-1)}(x).
\label{eq:inactive_invariance}
\end{equation}
Every bank except the active one therefore keeps its feature function exactly once the common module is frozen.

\subsubsection{Local experts and episode-level allocation}

Each group has a local expert that adapts the query and value projections
in transformer blocks $9$--$11$ under zero-based indexing. For either
projection and a column input $v\in\mathbb R^D$, the adapted map is
\begin{equation}
\begin{aligned}
&(W+\Delta W_m)v=Wv+B_m^E A_m^E v,
\quad A_m^E\in\mathbb R^{r_E\times D},\\&
B_m^E\in\mathbb R^{D\times r_E},\quad r_E=8.
\label{eq:expert_lora}
\end{aligned}
\end{equation}
Any fixed LoRA scaling is absorbed into the factors. The expert and its
local head are optimized by within-group cross-entropy, with the head
warm-started on revisits; it gates the frozen and adapted CLS tokens
as in AEMM~\cite{LMSRR}. The expert supplies two within-group scores for
$c\in\mathcal G_m$: the head logits $\tilde z_{E,c}(x)$, divided by their
calibration standard deviation, and the probabilities $p_E(c\mid m,x)$ of
a feature-space RDA.

Allocation is performed once per incoming episode, using a probe subset
$\mathcal P_t^{\mathrm{route}}\subseteq\mathcal D_t^{\mathrm{fit}}$.
Let $\mathcal H_m$ be the existing local heads associated with group $m$
and $p_j$ their locally normalized predictions. Define
\begin{equation}
G_t(m)=\frac{1}{|\mathcal H_m|}
\sum_{j\in\mathcal H_m}
\frac{1}{|\mathcal P_t^{\mathrm{route}}|}
\sum_{x\in\mathcal P_t^{\mathrm{route}}}
\max_{c\in\mathcal Y_j}p_j(c\mid x).
\label{eq:routing_score}
\end{equation}
Let $m^{\star}$ and $m^{(2)}$ denote the best and second-best groups.
The allocation reuses group $m^{\star}$ when
\begin{equation}
G_t(m^{\star})-G_t(m^{(2)})\geq \lambda_{m1}
\quad\text{and}\quad G_t(m^{\star})\geq \lambda_{m2};
\label{eq:routing_rule}
\end{equation}
otherwise it opens a new group, with $\lambda_{m1}=0.10$ and
$\lambda_{m2}=0.05$. With a single existing group the margin is taken as
zero, so a second group is opened; ties are resolved by a fixed order.
This rule allocates the local experts. Routed banks follow class
ownership instead: an episode with unseen classes opens a new bank, and
otherwise trains the bank that owns most of its classes, which keeps the
partition of Eq.~\eqref{eq:group_partition}.

\subsection{Causal Invariant Knowledge Calibration}
\label{sec:cikc}

CIKC acts in two stages. The training stage adds an invariance term to
the episode objective of the active spaces. The readout stage runs after
episode training: feature extraction uses evaluation mode and the
previously fixed geometry, nothing is back-propagated into the
representation, and synthetic-feature classifier alignment optimizes only
a classification head. Both stages use the same intervention. The
frozen backbone's CLS attention ranks the patches of each image; the
patches in the lower half for both the image and a donor image are
exchanged, covering $30\%$--$50\%$ of the image, so the object stays and
its background changes without any segmentation mask. We write $v(x)$
for such a view. The frozen memory $L_0$ takes part in neither stage.

\subsubsection{Training stage: invariance inside the observed signal subspace}

For the three spaces trained in an episode, namely the shared pathway,
the active routed bank, and the local expert, let $z$ be the
layer-normalized statistical feature of that space and let $U_{\mathrm{obs}}$
be an orthonormal basis of
\begin{equation}
\mathcal S_{\mathrm{obs}}=\operatorname{span}\{\mu_c-\mu_{c'}:c,c'\in\mathcal C_t\},
\label{eq:observed_signal}
\end{equation}
computed from the observed class means of the current group with the
episode-start features and kept fixed within the episode. Each training
image enters together with its view $v(x)$, and the loss of the space
becomes
\begin{equation}
\begin{aligned}
\mathcal L_{\mathrm{CIKC}}
=&\ \mathcal L_{\mathrm{cls}}(x,y)+\eta\,\mathcal L_{\mathrm{cls}}(v(x),y)
\\&+\beta\bigl\|U_{\mathrm{obs}}^{\top}\bigl(z(v(x))
-\operatorname{sg}[z(x)]\bigr)\bigr\|_2^2,
\end{aligned}
\label{eq:cikc_training}
\end{equation}
where $\mathcal L_{\mathrm{cls}}$ is the classification loss of that
space, $\eta=0.15$, and $\beta$ is set once, on the first batch of the
stream, so that the invariance term matches the classification loss in
magnitude; it then stays fixed. This last term, $\mathcal L_{\mathrm{inv}}$ in
Fig.~\ref{fig:arch}, asks the class-discriminative
coordinates of a background-swapped image to stay where those of the
original image are, and leaves every other direction free. The training
stage is used on streams with a background intervention generator (the
CUB streams), where the background is tied to the species; aerial scenes
or leaf textures have no comparable object--background split, so on the
other streams CIKC consists of its readout stage.

\subsubsection{Readout stage: paired intervention moments}

For an adapted feature map $z$, the readout stage uses a class-balanced
probe set $\mathcal P_t\subseteq\mathcal D_t^{\mathrm{fit}}$ and $K=4$
views $v_j(x)$ of each probe image. The intervention moment and the
counterfactual class means are
\begin{equation}
\begin{aligned}
&M_t^{\mathrm{new}}=\frac{1}{K|\mathcal P_t|}
\sum\nolimits_{x\in\mathcal P_t}\sum\nolimits_{j=1}^{K}\delta_{x,j}\delta_{x,j}^{\top},\\
&\delta_{x,j}=z(x)-z(v_j(x)),\\
&\mu_c^{do}=\frac{1}{K|\mathcal P_{t,c}|}
\sum\nolimits_{x\in\mathcal P_{t,c}}\sum_{j=1}^{K}z(v_j(x)),
\label{eq:paired_moment}
\end{aligned}
\end{equation}
where $\mathcal P_{t,c}$ holds the probes of class $c$. Writing
$z(v_j(x))=z(x)-s(x)+e_j(x)$, with a systematic shift $s(x)$ and
zero-mean residuals,
\begin{equation}
\mathbb E[\delta_{x,j}\delta_{x,j}^{\top}\mid x]
=s(x)s(x)^{\top}+\operatorname{Cov}(e_j(x)\mid x).
\label{eq:paired_interpretation}
\end{equation}
The moment is not centered, so the directions along which a background
change moves the features enter it in full. The counterfactual mean
$\mu_c^{do}$ averages only the swapped views and is therefore the class
mean with the background randomized. On streams without a background
generator, the two views are independent photometric perturbations,
$\delta_x=z(v_1(x))-z(v_2(x))$ enters with weight $1/2$, and
$\mu_c^{do}=\mu_c$.

When the current episode covers the entire class support of the space,
we refresh $M_t=M_t^{\mathrm{new}}$. Otherwise, the unnormalized sum and
the count of the previous moment decay by $\gamma_M=0.7$ before the new
pairs are added, so $M_t$ is a count-weighted average that favors recent
episodes; with no previous moment, $M_t=M_t^{\mathrm{new}}$.

\subsubsection{Signal-preserving projection and normalization}

Let $\mathcal Y_z$ be the classes represented in the current space, and
let $\overline\mu^{do}=|\mathcal Y_z|^{-1}\sum_c\mu_c^{do}$. The protected
signal subspace is spanned by the counterfactual class means,
\begin{equation}
\begin{aligned}
\mathcal S^{do} &=\operatorname{span}\{\mu_c^{do}-\mu_{c'}^{do}:c,c'\in\mathcal Y_z\}
\\&=\operatorname{span}\{\mu_c^{do}-\overline\mu^{do}:c\in\mathcal Y_z\},
\label{eq:signal_space}
\end{aligned}
\end{equation}
and we write $\mathcal S=\mathcal S^{do}$ below. When the background is
correlated with the class, the observed means separate partly along the
background and $\mathcal S_{\mathrm{obs}}$ carries that direction;
randomizing the background moves it out of $\mathcal S^{do}$, so the
readout stage can calibrate it.
Obtain an orthonormal basis $U\in\mathbb R^{d\times r_{\mathrm{sig}}}$
from all nonzero singular directions of the centered matrix of
counterfactual means, where
$r_{\mathrm{sig}}\leq\min(d,|\mathcal Y_z|-1)$. Define
\begin{equation}
P_{\perp}=I_d-UU^{\top},\qquad N=P_{\perp}M_tP_{\perp}.
\label{eq:nuisance_projection}
\end{equation}
Using all signal directions is essential for the exact preservation
property below. For $N\ne0$, its participation-ratio effective rank and
normalized nuisance matrix are
\begin{equation}
\begin{aligned}
r_{\mathrm{eff}}(N)&=\frac{[\operatorname{tr}(N)]^2}
{\|N\|_F^2},\\
\widetilde N&=\frac{r_{\mathrm{eff}}(N)}{d}
\frac{\operatorname{tr}(\Sigma_p)}{\operatorname{tr}(N)}N.
\end{aligned}
\label{eq:nuisance_normalization}
\end{equation}
If $N=0$, we define $\widetilde N=0$ without evaluating either ratio.
For nonzero $N$, $1\leq r_{\mathrm{eff}}(N)\leq\operatorname{rank}(N)$
and
\begin{equation}
\frac{\operatorname{tr}(\widetilde N)}{r_{\mathrm{eff}}(N)}
=\frac{\operatorname{tr}(\Sigma_p)}{d}.
\label{eq:normalization_identity}
\end{equation}
The operator is invariant to positive scalar rescaling of $M_t$, with
the class statistics fixed. If the mean differences span the entire
feature space, $P_{\perp}=0$ and calibration correctly reduces to the
uncalibrated model.

\subsubsection{Causal-RDA and exact evaluation}

Causal-RDA inflates covariance only along the projected intervention
directions:
\begin{equation}
\Sigma_c(\gamma,\lambda)
=(1-\gamma)\widehat\Sigma_c+\gamma\Sigma_p
+\lambda\widetilde N,\qquad\lambda\geq0.
\label{eq:causal_rda}
\end{equation}
This positive-definite matrix replaces $\Sigma_c(\gamma)$ in
Eq.~\eqref{eq:rda_score}, and the class mean $\mu_c$ there is replaced by
$\mu_c^{do}$. Causal-RDA calibrates the shared RDA readout $b_s$ and every
routed bank $b_r$, each with its own $\widetilde N$ and $\mu^{do}$; the local
experts keep $\lambda=0$. Let
\begin{equation}
H=\gamma\Sigma_p+\lambda\widetilde N=LL^{\top},\qquad
Q_cQ_c^{\top}=(1-\gamma)\widehat\Sigma_c,
\label{eq:woodbury_parts}
\end{equation}
where $L$ is a Cholesky factor and $Q_c\in\mathbb R^{d\times k_c}$
is an exact thin factor, with $k_c\leq\min(d,n_c-1)$. Define
$V_c=L^{-1}Q_c$, $K_cK_c^{\top}=I_{k_c}+V_c^{\top}V_c$, and
$u_c=L^{-1}(z-\mu_c^{do})$. Woodbury's identity and the determinant
lemma~\cite{Hager1989Inverse} give
\begin{equation}
\begin{aligned}
&(z-\mu_c^{do})^{\top}\Sigma_c(\gamma,\lambda)^{-1}(z-\mu_c^{do})
=\|u_c\|_2^2-\|K_c^{-1}V_c^{\top}u_c\|_2^2,\\&
\log\det\Sigma_c(\gamma,\lambda)
=2\sum_{j=1}^{d}\log L_{jj}
+2\sum_{j=1}^{k_c}\log(K_c)_{jj}.
\end{aligned}
\label{eq:woodbury_evaluation}
\end{equation}
Empty factors are allowed when $k_c=0$. These expressions are exact and
avoid a separate dense covariance inversion for each class. Changing
$\gamma$ or $\lambda$ requires updating the shared factor \emph{and}
the dependent class-specific factors.

\begin{proposition}[Signal preservation]\label{prop:signal}
Let $\Sigma\succ0$ be any uncalibrated covariance in the space and
$\Sigma_{\lambda}=\Sigma+\lambda\widetilde N$. For positive weights
$\nu_c$ summing to one, define the between-class scatter
$S_B=\sum_c\nu_c(\mu_c-\mu_{\nu})(\mu_c-\mu_{\nu})^{\top}$,
where $\mu_{\nu}=\sum_c\nu_c\mu_c$. For $v\ne0$, define the Fisher
ratio $J_{\lambda}(v)=v^{\top}S_Bv/(v^{\top}\Sigma_{\lambda}v)$.
Then
\begin{equation}
\begin{aligned}
J_{\lambda}(v)&=J_0(v),&&v\in\mathcal S\setminus\{0\},\\
J_{\lambda}(v)&=
\frac{v^{\top}\Sigma v}
{v^{\top}\Sigma v+\lambda v^{\top}\widetilde N v}J_0(v)
\leq J_0(v),&&v\ne0;
\end{aligned}
\label{eq:fisher_preservation}
\end{equation}
for $\lambda>0$ and $J_0(v)>0$, equality holds exactly when
$\widetilde N v=0$; and for a counterfactual class-mean difference $\Delta=\mu_c^{do}-\mu_{c'}^{do}\in\mathcal S$,
\begin{equation}
\Delta^{\top}U(U^{\top}\Sigma U)^{-1}U^{\top}\Delta
\leq\Delta^{\top}\Sigma_{\lambda}^{-1}\Delta
\leq\Delta^{\top}\Sigma^{-1}\Delta.
\label{eq:separation_bound}
\end{equation}
For the zero-dimensional signal space the left side is defined as zero.
\end{proposition}
\begin{IEEEproof}
$\widetilde N U=0$ gives $v^{\top}\Sigma_{\lambda}v=v^{\top}\Sigma v$ on
$\mathcal S$, and $\widetilde N\succeq0$ gives
$v^{\top}\Sigma_{\lambda}v\geq v^{\top}\Sigma v$ elsewhere, hence
Eq.~\eqref{eq:fisher_preservation}. The upper bound in
Eq.~\eqref{eq:separation_bound} follows from $\Sigma_{\lambda}\succeq\Sigma$;
the lower bound from restricting the variational maximization of the
Mahalanobis distance to $\mathcal S$.
\end{IEEEproof}
The covariance correction therefore inflates nothing inside the protected
signal subspace.

\paragraph{Nuisance-offset interpretation}
Write $\widetilde N=R\Lambda R^{\top}$ using only its positive
eigenvalues. For $\lambda>0$ and $\delta=z-\mu_c^{do}$,
\begin{equation}
\begin{aligned}
\delta^{\top}\Sigma_{\lambda}^{-1}\delta
&=\min_b\Bigl\{
(\delta-Rb)^{\top}\Sigma^{-1}(\delta-Rb)
\\&+\lambda^{-1}b^{\top}\Lambda^{-1}b\Bigr\}.
\label{eq:nuisance_offset}
\end{aligned}
\end{equation}
The quadratic term therefore permits a penalized offset in
$\mathcal S^{\perp}$. Equivalently, a Gaussian latent offset with
covariance $\lambda\Lambda$ produces the inflated covariance by
marginalization. The full RDA score also includes its log determinant.

\subsubsection{Causal classifier alignment}

Classifier alignment~\cite{SLCA} trains the shared global head on balanced synthetic
features while freezing $z_s$. Draw
$c\sim\operatorname{Uniform}(\mathcal Y_t)$ and
$\widetilde z\sim\mathcal N(\mu_c,\Sigma_c(\gamma))$.
Let $R_q\Lambda_qR_q^{\top}$ contain the largest
$q=\min\{5,\operatorname{rank}(\widetilde N)\}$ positive eigenpairs.
Construct
\begin{equation}
{\widetilde z}'=\widetilde z+R_q\Lambda_q^{1/2}\xi,
\qquad\xi\sim\mathcal N(0,I_q).
\label{eq:synthetic_perturbation}
\end{equation}
For $q=0$, set $\widetilde z'=\widetilde z$. If $p_W$ denotes the
global head distribution, the causal alignment objective is
\begin{equation}
\begin{aligned}
&\mathcal L_{\mathrm{Causal\text{-}CA}}(W)
=\mathbb E_{c,\widetilde z,\xi}\bigl[
- \lambda_{c1} \log p_W(c\mid\widetilde z)\\
&- \lambda_{c2} \log p_W(c\mid\widetilde z')\\
&+ \lambda_{c3} D_{\mathrm{KL}}\bigl(
\operatorname{sg}[p_W(\cdot\mid\widetilde z)]
\,\|\,p_W(\cdot\mid\widetilde z')\bigr)\bigr],
\end{aligned}
\label{eq:causal_ca}
\end{equation}
\noindent where $\lambda_{c1}$, $\lambda_{c2}$ and $\lambda_{c3}$ weight the three terms and are set to $(0.85,0.15,0.20)$. The standard alternative minimizes
$\mathbb E[-\log p_W(c\mid\widetilde z)]$. Both heads are trained
from the same pre-alignment initialization and compared on calibration
data. The KL target is detached within each update; the clean
cross-entropy still trains the head. Synthetic perturbations leave the
projection onto $\mathcal S$ unchanged.

\subsection{Probability-Conserving Global Readout}
\label{sec:readout}

\subsubsection{Temperature calibration and bank comparability}

For a global score vector $s_h(x)$, a positive temperature $T_h$ gives
\begin{equation}
p_h(c\mid x)=
\frac{\exp\{s_{h,c}(x)/T_h\}}
{\sum_{j\in\mathcal Y_t}\exp\{s_{h,j}(x)/T_h\}},
\label{eq:temperature}
\end{equation}
\noindent where $h\in\{L_0,a,b_s\}$. Temperatures are fitted using calibration NLL~\cite{Guo2017Calibration}. Bank-specific RDA scores
are normalized within their own class support, with one temperature $T_B$
shared by all banks:
\begin{equation}
p_m(c\mid m,x)=
\frac{\exp\{s_{m,c}(x)/T_B\}}
{\sum_{j\in\mathcal G_m}\exp\{s_{m,j}(x)/T_B\}}.
\label{eq:bank_conditional}
\end{equation}
The hierarchical routed distribution is
\begin{equation}
\begin{aligned}
P_0(m\mid x)&=\sum_{c\in\mathcal G_m}p_{L_0}(c\mid x),\\
p_{b_r}^{\mathrm{hier}}(c\mid x)
&=P_0(m\mid x)p_m(c\mid m,x),\qquad c\in\mathcal G_m.
\end{aligned}
\label{eq:hierarchical_readout}
\end{equation}
It is a normalized distribution with bank marginal $P_0(m\mid x)$.
Adding a class-independent offset to any bank's scores leaves it
unchanged. Temperatures are applied before the hierarchy, as in
Eqs.~\eqref{eq:temperature}--\eqref{eq:bank_conditional}; applying a
further global temperature to the assembled distribution would generally
alter its bank marginals.

An alternative explicitly calibrates bank score scales and offsets:
\begin{equation}
p_{b_r}^{\mathrm{aff}}(c\mid x)=
\frac{\exp\{a_m s_{m,c}(x)+b_m\}}
{\sum_n\sum_{j\in\mathcal G_n}
\exp\{a_n s_{n,j}(x)+b_n\}},
\label{eq:affine_readout}
\end{equation}
\noindent where $a_m=e^{\theta_m}$ with $|\theta_m|\leq16$ and
$b_m\in\mathbb R$; a common offset leaves Eq.~\eqref{eq:affine_readout}
unchanged. The parameters minimize calibration NLL after each bank's
scores are centered. This alternative is fitted only when the
admissible calibration data cover all participating banks; otherwise the
hierarchical readout is used. Identity calibration is retained unless
the fit improves calibration accuracy, with NLL breaking ties. When available, the fitted
alternative and Eq.~\eqref{eq:hierarchical_readout} are compared on
calibration data.
Only the hierarchical version has the exact $L_0$-marginal identity.
Parameters of unsupported inactive banks are retained when their
calibration examples are unavailable.

\subsubsection{Reliability-dependent normalized fusion}

Let $\mathcal H=\{L_0,a,b_s,b_r\}$ and choose nonnegative static
weights $\pi_h$ with $\sum_h\pi_h=1$, fitted by calibration NLL on
clean images alone or jointly with their intervention views under a weak
pull towards uniform weights; the criterion of
Section~\ref{sec:optimization} chooses between the two. Heads with
$\pi_h=0$ are excluded. Reliability is measured on two views of the query
itself, with fixed seeds: $v_1$ shuffles the positions of its
low-attention patches and $v_2$ replaces them by their mean color plus
small noise. No other test image is involved. Let $\widehat c_h(x)$ be the
class predicted by head $h$ on $x$, and let
$\Delta_h(x,v)=\log p_h(\widehat c_h(x)\mid v)-\max_{c\ne\widehat c_h(x)}\log p_h(c\mid v)$
be the margin of that prediction on view $v$; it turns negative once the
view changes the prediction. We define
\begin{equation}
\begin{aligned}
r_h(x)&=\operatorname{mean}_v\Delta_h(x,v),\\
\widehat r_h(x)&=\frac{r_h(x)-\mu_h^{\mathrm{cal}}}
{\sigma_h^{\mathrm{cal}}+\varepsilon},\\
\omega_h(x;\kappa)&=
\frac{\pi_h\exp\{\kappa\widehat r_h(x)\}}
{\sum_{j\in\mathcal H}\pi_j\exp\{\kappa\widehat r_j(x)\}},
\qquad\kappa\geq0.
\end{aligned}
\label{eq:reliability_weights}
\end{equation}
The standardization moments are computed on calibration data and frozen
at inference. With only one seen class, fusion is unnecessary and the
class probability is one. Otherwise, the final fused distribution is
the normalized logarithmic pool~\cite{GenestZidek1986}
\begin{equation}
\begin{aligned}
f_c(x)&=\sum_{h\in\mathcal H}\omega_h(x;\kappa)
\log p_h(c\mid x),\\
p(c\mid x)&=\frac{\exp f_c(x)}
{\sum_{j\in\mathcal Y_t}\exp f_j(x)}.
\end{aligned}
\label{eq:normalized_fusion}
\end{equation}
The denominator is essential: a weighted sum of log probabilities is
generally not itself a normalized log probability. At $\kappa=0$,
$\omega_h=\pi_h$ exactly, recovering static fusion. All normalization is
implemented with log-sum-exp operations.

\subsubsection{Expert injection with fixed group marginals}

For the fused distribution, define
\begin{equation}
\begin{aligned}
&P(m\mid x)=\sum\nolimits_{c\in\mathcal G_m}p(c\mid x),\\&
p(c\mid m,x)=\frac{p(c\mid x)}{P(m\mid x)}.
\label{eq:fused_conditionals}
\end{aligned}
\end{equation}
The softmax-based construction gives positive group masses. A local
expert is calibrated with one shared temperature $T_E$ and normalized
within $\mathcal G_m$, and its
knowledge is injected by
\begin{equation}
\begin{aligned}
p^{\star}(c\mid x)&=P(m\mid x)
\Bigl[(1-\alpha)p(c\mid m,x)
\\&+\alpha p_E(c\mid m,x)\Bigr],
\label{eq:expert_injection}
\end{aligned}
\end{equation}
\noindent where $c\in\mathcal G_m$ and $0\leq\alpha\leq1$, or by
tilting the conditional odds with the head logits,
\begin{equation}
p^{\star}(c\mid x)=P(m\mid x)\,
\frac{p(c\mid m,x)\,e^{\alpha\tilde z_{E,c}(x)}}
{\sum_{c'\in\mathcal G_m}p(c'\mid m,x)\,e^{\alpha\tilde z_{E,c'}(x)}}.
\label{eq:expert_tilt}
\end{equation}
Since each conditional distribution sums to one,
\begin{equation}
\sum_{c\in\mathcal G_m}p^{\star}(c\mid x)=P(m\mid x),\qquad
\sum_{c\in\mathcal Y_t}p^{\star}(c\mid x)=1.
\label{eq:mass_conservation}
\end{equation}
At $\alpha=0$, the original fused distribution is recovered. Thus an
expert can redistribute probability only within its own group, and the
group decision $\arg\max_m P(m\mid x)$ is unchanged.

\subsection{Calibration and Sequential Optimization}
\label{sec:optimization}

\subsubsection{Counterfactual calibration criterion}

All choices are made without test labels. On streams without an input
intervention generator, feature-level calibration uses fixed symmetric views
$z^{(j,\pm)}=z\pm\sqrt{\lambda_j}\,r_j$, where
$(\lambda_j,r_j)$ are retained eigenpairs of $\widetilde N$. These
eigenvalues are distinct from the calibration strength $\lambda$ in
Eq.~\eqref{eq:causal_rda}. If no positive eigenvalue is present, use
the identity view. The same views are used for all candidates being
compared. When an input intervention generator is available, and for
full-system fusion selection and reliability estimation, we instead use
fixed input-level views, with all pathways processing the same
transformed image. This defines a common intervention across different
feature spaces and also applies to $L_0$, which has no projected nuisance
operator. On the CUB streams these are the attention-guided background
swaps, and otherwise the prescribed input transformations are fixed
before candidate comparison.

For a candidate setting $\vartheta$, let $\widehat y_i^0(\vartheta)$
and $\widehat y_i^v(\vartheta)$ be predictions for clean calibration
example $(x_i,y_i)$ and its fixed view $v\in\mathcal V_i$. Define
\begin{equation}
\begin{aligned}
H_0(\vartheta)&=\sum_i
\mathbf 1[\widehat y_i^0(\vartheta)=y_i],\\
H_{\mathrm{cf}}(\vartheta)&=\sum_i\sum_{v\in\mathcal V_i}
\mathbf 1[\widehat y_i^v(\vartheta)=y_i],\\
H_{\mathrm{cc}}(\vartheta)&=\sum_i\sum_{v\in\mathcal V_i}
\mathbf 1[\widehat y_i^0(\vartheta)=y_i
\ \wedge\ \widehat y_i^v(\vartheta)=\widehat y_i^0(\vartheta)].
\end{aligned}
\label{eq:calibration_counts}
\end{equation}
Here correct consistency is rewarded only when the clean prediction is
correct. Let $\mathrm{NLL}_0$ and $\mathrm{NLL}_{\mathrm{cf}}$ denote
mean negative log likelihood over clean examples and intervention views,
respectively. Given a candidate set $\Omega$ containing a baseline
$\vartheta_0$, first impose the clean-accuracy constraint
\begin{equation}
\Omega_{\mathrm{safe}}=
\{\vartheta\in\Omega:H_0(\vartheta)\geq H_0(\vartheta_0)\}.
\label{eq:calibration_guard}
\end{equation}
Then select
\begin{equation}
\begin{aligned}
&\vartheta^{\star} \in
\underset{\vartheta\in\Omega_{\mathrm{safe}}}{\operatorname{arg\,max}_{\mathrm{lex}}}
\Bigl(H_{\mathrm{cf}}(\vartheta)+H_{\mathrm{cc}}(\vartheta),
\\&-\mathrm{NLL}_0(\vartheta)-\mathrm{NLL}_{\mathrm{cf}}(\vartheta)\Bigr).
\label{eq:calibration_selection}
\end{aligned}
\end{equation}
On a complete tie, we prefer the baseline; among tied non-baseline
numerical settings, we prefer the smallest intervention strength.
The baseline is $\lambda=0$ for Causal-RDA, the standard head for
classifier alignment, and $\kappa=0$ for reliability fusion. The guard
keeps clean calibration accuracy at least at the level of the baseline.

\subsubsection{Out-of-fold gating of expert injection}

We choose the injection form, Eq.~\eqref{eq:expert_injection} or
Eq.~\eqref{eq:expert_tilt}, and $\alpha\in\{0,0.03,0.1,0.3,1\}$ using up
to four folds (fewer when a class has fewer calibration objects)
partitioned by object identity, so all views of an object remain in the
same fold. Conditioned on the learned representations and their fixed
geometries, readout calibration parameters used for a fold's predictions
are fit using the other folds. The representation and local experts are
trained on the separate fitting split. Concatenating the
held-out predictions gives $H_{\mathrm{OOF}}(\alpha)$ and
$\mathrm{NLL}_{\mathrm{OOF}}(\alpha)$. A positive candidate is eligible
only if
\begin{equation}
\begin{aligned}
&H_{\mathrm{OOF}}(\alpha)>H_{\mathrm{OOF}}(0)
\quad\text{and}\\&
\mathrm{NLL}_{\mathrm{OOF}}(\alpha)
\leq\mathrm{NLL}_{\mathrm{OOF}}(0).
\label{eq:oof_gate}
\end{aligned}
\end{equation}
Among $\alpha=0$ and the eligible candidates of either form, we rank
the out-of-fold predictions by Eq.~\eqref{eq:calibration_selection} and
prefer the smaller $\alpha$ on ties. Calibration parameters are
subsequently refit on the whole calibration memory.

\subsubsection{Training and inference procedure}

Each episode first allocates a bank and an expert and fixes the geometry
of new spaces. Training then updates the shared pathway with
Eq.~\eqref{eq:shared_objective}, the active bank with masked CosFace and
the local expert with within-group cross-entropy, each through
Eq.~\eqref{eq:cikc_training} on streams with background interventions.

After training, in evaluation mode, the learner updates all statistics,
estimates the intervention moments, builds the projected operators,
selects Causal-RDA strengths and aligns the standard and causal heads on
synthetic features. Temperatures, readout
choices, fusion parameters, and expert injection are calibrated on the
calibration memory. On the CUB streams, the counterfactual means and
interference moments of the final readout are re-estimated once from the
arrived fitting images, without gradient updates.

The RDA shrinkage candidates are defined as
$\{0.1,\allowbreak 0.25,\allowbreak 0.5,\allowbreak 0.75,\allowbreak 0.9,\allowbreak 0.95,\allowbreak 0.99,\allowbreak 1\}$ ($\{0.75,\allowbreak 0.85,\allowbreak 0.9,\allowbreak 0.95,\allowbreak 0.99,\allowbreak 1\}$
for small-sample spaces), and Causal-RDA strength candidates are
$\{0,\allowbreak 0.1,\allowbreak 0.25,\allowbreak 0.5,\allowbreak 1,\allowbreak 2\}$ on natural streams and
$\{0,\allowbreak 0.5,\allowbreak 1,\allowbreak 2,\allowbreak 5,\allowbreak 10,\allowbreak 100,\allowbreak \infty\}$ under counterfactual calibration, where $\lambda=\infty$ runs RDA on the projection onto $\ker\widetilde N$. Classifier alignment uses
$256$ synthetic examples per class and $10$ epochs, with samples redrawn
each epoch and SGD learning rate $0.005$.

\begin{table*}[t]
\centering
\footnotesize
\caption{Continual benchmarks. The last column is the per-episode budget of \method{} ($1\times$); trained baselines receive three times the steps on the class-revisit streams and two passes per stage on the cross-domain streams ($3\times$).}
\label{tab:benchmarks}
\setlength{\tabcolsep}{5.2pt}
\begin{tabularx}{\textwidth}{ll>{\raggedright\arraybackslash}Xccll}
\toprule
Regime & Stream & Dataset(s) & Classes & Episodes & Revisits & Budget per episode \\
\midrule
\multirow{3}{*}{Class revisit} & C100-R3 & CIFAR-100 & 100 & 30 & 10 groups $\times$ 3 visits & 38 steps, batch 32 \\
 & C100-R2 & CIFAR-100 & 100 & 50 & 25 groups $\times$ 2 visits & 15 steps, batch 32 \\
 & CUB-R3 & CUB-200 & 170 & 51 & 17 groups $\times$ 3 visits & 38 steps, batch 32 \\
\midrule
\multirow{2}{*}{Cross-domain} & Seven-domain & CIFAR-10/100, TinyImageNet, ImageNet-R, CropDisease, CUB-200, RESISC45 & 790 & 7 & -- & one pass per stage \\
 & Three-domain & TinyImageNet, CropDisease, RESISC45 (TCR / CRT / RTC) & 280 & 3 & -- & one pass per stage \\
\midrule
\multirow{3}{*}{Counterfactual} & CUB-CF & CUB-200, low-attention patches swapped & 170 & -- & 6 views / object & evaluation only \\
 & Held-out family & CUB-200, ground-truth foreground composited & 170 & -- & 6 views / object & evaluation only \\
 & CUB-SC & CUB-200, background tied to class ($p=0.9$; indep./rev.\ panels) & 170 & 51 & 17 groups $\times$ 3 visits & 38 steps, batch 32 \\
\bottomrule
\end{tabularx}
\end{table*}

\subsection{Parameter and Computational Costs}
\label{sec:complexity}

For a $12$-block transformer with $D=768$, the shared bottleneck pathway
and the common routed module each contain approximately $1.19$ million
adapter parameters, including biases. Each additional routed bank uses
$12(2Dr_b+1)=147{,}468$ parameters, excluding its classification head.
An expert adapting two projections in three blocks uses
$3\times2\times2Dr_E=73{,}728$ low-rank parameters, also excluding its
head. Thus the parameter bank grows with the allocated groups, not necessarily with the episode arrivals.

For a $d$-dimensional space, dense moment storage requires
$O(|\mathcal Y_z|d^2)$ memory, growing with the classes and spaces. Given thin scatter
factors, each Causal-RDA setting requires a shared $O(d^3)$ Cholesky
factorization and class-specific preprocessing of
$O(d^2k_c+dk_c^2+k_c^3)$. Precomputing
$W_c=V_cK_c^{-\top}$ yields
$\|K_c^{-1}V_c^{\top}u_c\|_2^2=\|W_c^{\top}u_c\|_2^2$.
With cached $L^{-1}\mu_c^{do}$, a query needs one shared $O(d^2)$ triangular
solve and $O(dk_c+d)$ work per class.

CIKC adds $K$ views per probe image at the readout stage and one swapped
view per training image at the training stage. At inference, the forward
passes of banks, experts and reliability views are independent and can
run in parallel; the readout chain is vector operations only.

\section{Experiments}
\label{sec:experiments}
\setlength{\textfloatsep}{7pt plus 2pt minus 2pt}
\setlength{\dbltextfloatsep}{7pt plus 2pt minus 2pt}
\setlength{\floatsep}{5pt plus 2pt minus 1pt}
\setlength{\dblfloatsep}{5pt plus 2pt minus 1pt}
\setlength{\intextsep}{6pt plus 2pt minus 1pt}
\setlength{\abovecaptionskip}{3pt plus 1pt}
\raggedbottom

We evaluate \method{} under a strict protocol: no task, domain, or group identifier at inference, every test query classified alone ($B=1$), no exemplar replay in training, and all classes seen so far competing in one label space. One architecture with one set of calibration rules faces two regimes that earlier work treats separately, \emph{class revisits} under shifting appearance and \emph{heterogeneous domain expansion}. The evaluation answers five questions: (i) does one system win both regimes (Section~\ref{sec:exp_main}); (ii) why are both adaptation pathways and class-set bank ownership needed (Section~\ref{sec:exp_paths}); (iii) what does each component carry (Section~\ref{sec:exp_attribution}); (iv) is CIKC safe without confounding and effective with it (Section~\ref{sec:exp_cikc}); and (v) how does the calibrated readout support identifier-free inference, and at what cost (Sections~\ref{sec:exp_readout}--\ref{sec:exp_efficiency}).

\subsection{Experimental Setup}
\label{sec:exp_setup}

\noindent
\textbf{Benchmarks.}
Table~\ref{tab:benchmarks} lists the streams.
\emph{Class-revisit streams} bring class groups back under shifted appearance or few samples: C100-R3 and the longer C100-R2 on CIFAR-100~\cite{Cifar100}, and CUB-R3 on 170 species of CUB-200~\cite{CUB200}, where R$k$ means that each class group is visited $k$ times.
\emph{Cross-domain streams} add a new dataset at each stage: the 790-class seven-domain sequence~\cite{LMSRR} CIFAR-10 $\rightarrow$ CIFAR-100 $\rightarrow$ TinyImageNet~\cite{TinyImageNet} $\rightarrow$ ImageNet-R~\cite{ImageNetR} $\rightarrow$ CropDisease~\cite{CropDisease} $\rightarrow$ CUB-200 $\rightarrow$ RESISC45~\cite{RESISC45}, and the three orders TCR, CRT and RTC of TinyImageNet, CropDisease and RESISC45.
\emph{Counterfactual benchmarks} change the background and keep the object: CUB-CF swaps the low-attention patches of 850 CUB-200 development objects ($6$ views each); a held-out family composites the true foreground onto other backgrounds and is used only for evaluation; and CUB-SC trains with a background that matches the class in $90\%$ of the images and tests on independent and reversed backgrounds.

\begin{table*}[t]
\centering
\footnotesize
\setlength{\tabcolsep}{4pt}
\caption{Class-revisit streams (\%), \evalsplit, strict per-query prediction ($B=1$) without identifiers. All baselines are re-run under one protocol; trained baselines use the $3\times$ budget and training-free ones are marked no-train. Best in bold, second best underlined; \na{} marks a run that is not available; $^{\dagger}$: development split.}
\label{tab:main_revisit}
\begin{tabularx}{\linewidth}{llYYYYYY}
\toprule
 & & \multicolumn{2}{c}{C100-R3} & \multicolumn{2}{c}{C100-R2} & \multicolumn{2}{c}{CUB-R3} \\
\cmidrule(lr){3-4}\cmidrule(lr){5-6}\cmidrule(lr){7-8}
Method & Budget & Last~$\uparrow$ & Avg$^{\dagger}$~$\uparrow$ & Last~$\uparrow$ & Avg$^{\dagger}$~$\uparrow$ & Last~$\uparrow$ & Avg$^{\dagger}$~$\uparrow$ \\
\midrule
SimpleCIL~\cite{Revisiting} & no-train & 70.8 & 76.4 & 70.4 & 74.0 & 76.1 & 78.5 \\
RanPAC~\cite{Ranpac} & no-train & 74.5 & 73.8 & 76.6 & 76.6 & 74.5 & 69.3 \\
FeCAM~\cite{FeCAM} & no-train & 73.0 & 78.0 & 72.5 & 75.8 & 76.9 & 77.6 \\
L2P~\cite{LearningPrompt} & 3$\times$ & 74.1 & 76.2 & 62.4 & 64.5 & 50.8 & 56.4 \\
DualPrompt~\cite{Dualprompt} & 3$\times$ & 74.6 & 75.7 & 62.0 & 64.6 & 54.1 & 57.8 \\
CODA-Prompt~\cite{CODAPrompt} & 3$\times$ & 78.2 & 79.1 & 61.6 & 65.6 & 56.8 & 58.1 \\
InfLoRA~\cite{InfLoRA} & 3$\times$ & 82.5 & 85.7 & 71.2 & 72.9 & 71.4 & 74.2 \\
SD-LoRA~\cite{SDLoRA} & 3$\times$ & 82.8 & 82.9 & 76.6 & 76.5 & 74.2 & 74.6 \\
APT~\cite{APT} & 3$\times$ & 82.7 & 85.4 & 75.4 & 76.2 & 57.9 & 63.0 \\
RSIAT~\cite{RSIAT} & 3$\times$ & \second{84.5} & \second{86.8} & \second{79.6} & \second{79.7} & \second{77.0} & 75.8 \\
EASE~\cite{Zhou2024EASE} & 3$\times$ & 70.8 & 76.4 & 70.5 & 73.9 & 76.4 & \second{79.4} \\
SEMA~\cite{SEMA} & 3$\times$ & 75.9 & 79.0 & \na & \na & 65.9 & 71.0 \\
LEAR~\cite{LEAR} & 3$\times$ & 69.3 & 75.7 & 67.2 & 70.6 & 70.2 & 74.2 \\
\midrule
\oursrow \method{} (ours) & 1$\times$ & \best{88.6} & \best{90.5} & \best{85.2} & \best{88.9} & \best{84.1} & \best{84.0} \\
\bottomrule
\end{tabularx}
\end{table*}

\noindent
\textbf{Protocol.}
At each stage, the training split is partitioned into a fitting split for parameter updates and a disjoint calibration split. All post-hoc selection quantities in \method{}---including covariance shrinkage rates, CIKC regularization strengths, affine bank temperatures, reliability fusion weights, and out-of-fold expert gates---are estimated exclusively on the calibration memory, which keeps $35$ images per class on the CIFAR-100 streams, $4$ on the CUB streams and about $5\%$ of the training images on the domain sequences (one image per class costs at most $1.6$~pp on development data); CIKC regularization strengths are selected via the counterfactual criterion of Eq.~\eqref{eq:calibration_selection}. All model states and calibration parameters are frozen before the official test split is evaluated once. The main results are reported on it ($10{,}000$ images for each CIFAR-100 stream, $1{,}700$ objects for CUB-R3, $4{,}993$ for CUB-SC, $58{,}786$ for the seven-domain sequence and $26{,}992$ for each three-domain order); quantities that need predictions after every stage use a development split held out from the training data ($^{\dagger}$). Baselines that rely on test-batch statistics are examined in Section~\ref{sec:exp_protocol}.

\noindent
\textbf{Metrics.}
Three continual metrics summarize each stream: \emph{Last}, the cumulative accuracy across all seen classes after the final episode; \emph{Avg}, the mean cumulative accuracy across all stream prefixes; and \emph{FM}, the average forgetting measured from each group's peak accuracy to its terminal accuracy. On cross-domain sequences, following~\cite{LMSRR}, \emph{Avg} denotes the mean accuracy across all domains after the final stage, supplemented by \emph{LA} (learning accuracy immediately after each domain's stage) and the order sensitivity \emph{Spread} across TCR, CRT, and RTC.

\begin{table}[!t]
\centering
\footnotesize
\setlength{\tabcolsep}{2.3pt}
\caption{Cross-domain streams (\%), \evalsplit, strict per-query prediction ($B=1$) without domain identifiers. Left: seven-domain sequence with 790 classes, ranked by the domain average (Avg). Right: domain average of the three-domain sequence in each of its three orders. Best in bold, second best underlined; $^{\dagger}$: development split.}
\label{tab:main_cross}
\begin{tabularx}{\linewidth}{lYYYYYYY}
\toprule
 & \multicolumn{4}{c}{Seven-domain} & \multicolumn{3}{c}{Three-domain, Avg $\uparrow$} \\
\cmidrule(lr){2-5}\cmidrule(lr){6-8}
Method & Avg~$\uparrow$ & Last~$\uparrow$ & LA$^{\dagger}$~$\uparrow$ & FM$^{\dagger}$~$\downarrow$ & TCR & CRT & RTC \\
\midrule
SimpleCIL~\cite{Revisiting} & 69.5 & 66.0 & 72.3 & 4.3 & 75.2 & 75.2 & 75.2 \\
RanPAC~\cite{Ranpac} & 61.5 & 72.3 & 62.7 & 2.3 & 79.6 & 79.6 & 79.6 \\
FeCAM~\cite{FeCAM} & 76.0 & 82.6 & 75.5 & \best{0.8} & 84.1 & 84.1 & 84.1 \\
L2P~\cite{LearningPrompt} & 53.1 & 51.3 & 62.2 & 10.7 & \na & \na & \na \\
DualPrompt~\cite{Dualprompt} & 56.6 & 53.7 & 65.0 & 10.2 & \na & \na & \na \\
CODA-Prompt~\cite{CODAPrompt} & 55.3 & 50.5 & 66.1 & 12.2 & \na & \na & \na \\
InfLoRA~\cite{InfLoRA} & 68.9 & 76.1 & 75.7 & 8.7 & 88.7 & \second{90.1} & 89.7 \\
SD-LoRA~\cite{SDLoRA} & 72.1 & 85.3 & 78.0 & 7.5 & 87.2 & 87.2 & 87.3 \\
APT~\cite{APT} & 59.1 & 58.3 & 70.6 & 14.2 & \na & \na & \na \\
RSIAT~\cite{RSIAT} & \second{78.4} & \second{90.9} & \second{85.2} & 9.6 & \second{91.6} & 87.5 & \second{90.0} \\
EASE~\cite{Zhou2024EASE} & 67.6 & 64.1 & 70.3 & 4.0 & \na & \na & \na \\
SEMA~\cite{SEMA} & 71.4 & 70.4 & 78.3 & 8.8 & \na & \na & \na \\
LEAR~\cite{LEAR} & 66.8 & 72.5 & 78.0 & 13.8 & 82.1 & 83.4 & 82.3 \\
\midrule
\oursrow \method{} (ours) & \best{89.5} & \best{94.1} & \best{89.5} & \second{0.9} & \best{93.6} & \best{93.1} & \best{92.8} \\
\bottomrule
\end{tabularx}
\end{table}

\noindent
\textbf{Baselines.}
We benchmark against thirteen representative pre-trained ViT continual learners spanning four methodological families:
(1) \emph{analytic and Gaussian statistical learners} on frozen features: SimpleCIL~\cite{Revisiting}, RanPAC~\cite{Ranpac}, and FeCAM~\cite{FeCAM};
(2) \emph{prompt-based methods}: L2P~\cite{LearningPrompt}, DualPrompt~\cite{Dualprompt}, CODA-Prompt~\cite{CODAPrompt}, and APT~\cite{APT};
(3) \emph{adapter and low-rank subspace methods}: InfLoRA~\cite{InfLoRA}, SD-LoRA~\cite{SDLoRA}, and RSIAT~\cite{RSIAT};
and (4) \emph{modular expansion and mixture methods}: EASE~\cite{Zhou2024EASE}, SEMA~\cite{SEMA}, and LEAR~\cite{LEAR}.
Every baseline uses the identical ViT-B/16 backbone~\cite{Vit}, initialization, and data splits, and trained baselines run with the $3\times$ budget of Table~\ref{tab:benchmarks} (up to $+11.4$~pp over $1\times$ on the development split), where reruns of RSIAT, SD-LoRA and InfLoRA vary by at most $0.9$~pp across seeds; auxiliary post-stage operations (e.g., classifier alignment or feature reconstruction) are permitted and explicitly audited in Section~\ref{sec:exp_efficiency}.

\begin{figure}[!tb]
\centering
\includegraphics[width=\columnwidth]{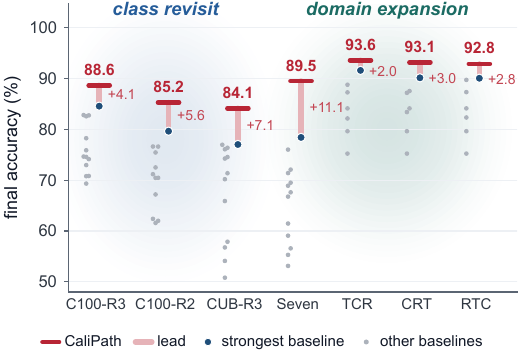}
\caption{All seven streams side by side, each on its main metric (Last for the class-revisit streams C100-R3, C100-R2 and CUB-R3; Avg for the domain-expansion streams). Crimson bar: \method{}, with its value; rose stem: its lead over the strongest baseline of the stream (blue dot); grey dots: every other baseline that reports the stream.}
\label{fig:streams}
\end{figure}

\noindent
\textbf{Implementation.}
\method{} keeps the ViT-B/16 backbone strictly frozen. The shared pathway inserts a parallel bottleneck adapter across all 12 transformer blocks; each routed bank allocates a lightweight rank-8 parallel branch with a zero-initialized gate per block; and each local expert attaches a rank-8 LoRA module to the query and value projections of blocks 9--11. Prior to training each bank, the calibration split selects whether bank features are extracted from the final block or the mean of the last four blocks, keeping the bank's training head, distillation anchor, and Gaussian statistics locked to that readout layer thereafter. CIKC uses at most 128 class-balanced probe images per episode. Shared pathway and banks use SGD (learning rate $0.01$, momentum $0.9$), experts SGD at $0.03$; training heads use CosFace (scale $40$, margin $0.1$), the global readout a cosine scale of $16$; single runs use seed 2026. Every other hyperparameter is either fixed for all benchmarks or selected on the calibration split by the rules above; none is tuned per benchmark.

\begin{table*}[t]
\centering
\footnotesize
\setlength{\tabcolsep}{4pt}
\caption{Ablation of the two adaptation pathways (\%; Last on the class-revisit streams, Avg on the domain streams; development split). All three CUB-R3 entries come from one run with training-stage CIKC.}
\label{tab:ablation}
\begin{tabularx}{\linewidth}{lYYYYYYY}
\toprule
 & C100-R3 & C100-R2 & CUB-R3 & Seven & TCR & CRT & RTC \\
\midrule
shared pathway only & \second{88.8} & \second{84.4} & \second{83.3} & \second{84.3} & 91.0 & \second{91.5} & 90.8 \\
routed banks only & 87.2 & 81.5 & 82.1 & \best{88.8} & \best{93.7} & \best{93.0} & \best{93.0} \\
\oursrow both pathways (\method{}) & \best{89.1} & \best{84.8} & \best{83.8} & \best{88.8} & \second{93.5} & \best{93.0} & \second{92.7} \\
\bottomrule
\end{tabularx}
\end{table*}

\subsection{Main Results: Both Regimes Won}
\label{sec:exp_main}

Fig.~\ref{fig:streams} gives the overview: on each of the seven streams, \method{} is ahead of the strongest baseline of that stream, by $2.0$ to $11.1$~pp.

\begin{figure*}[t]
\centering
\includegraphics[width=\textwidth]{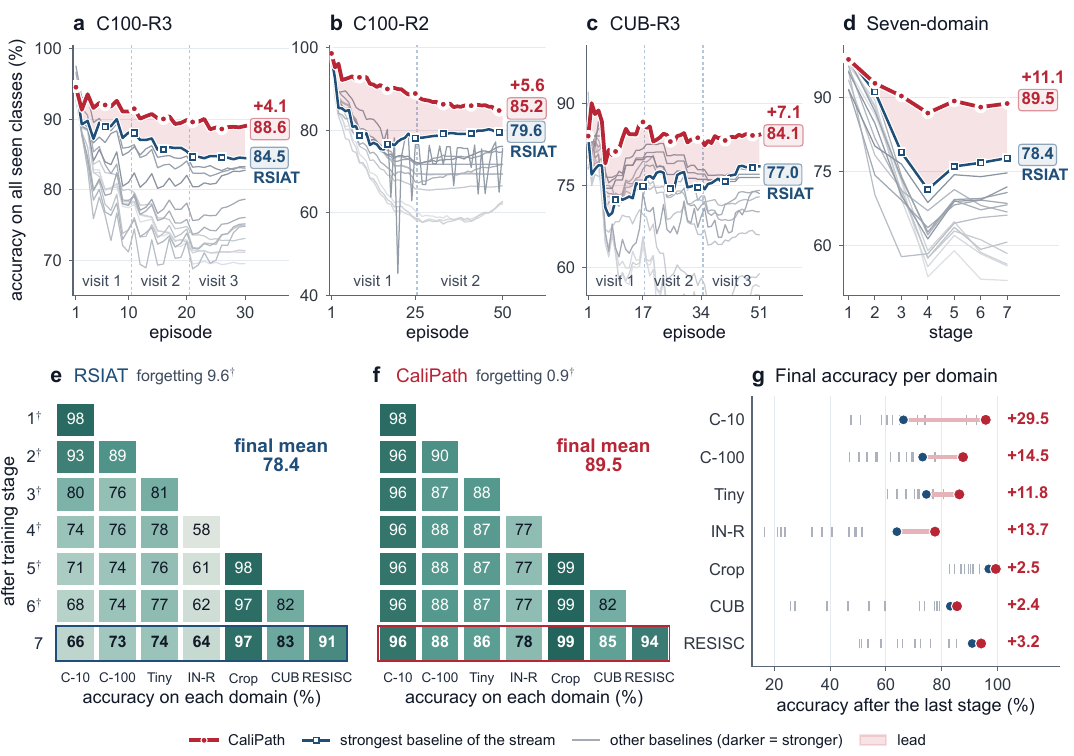}
\caption{Main results. (a--d) Accuracy on all seen classes after each episode of the three class-revisit streams and after each stage of the seven-domain sequence; \method{} in crimson, the strongest baseline of each stream in blue, the other baselines in grey, with the lead shaded. (e, f) Seven-domain sequence: accuracy on each domain (columns) after each training stage (rows) for RSIAT and \method{}; forgetting appears as a column fading downwards. (g) Accuracy per domain after the last stage; ticks are the other baselines. End labels and last rows: test split; trajectories, earlier stages and forgetting: development split ($^{\dagger}$).}
\label{fig:main}
\end{figure*}

\noindent
\textbf{Class revisits.}
\method{} achieves the highest final accuracy (\emph{Last}) and the highest prefix mean (\emph{Avg}) on all three revisit streams (Table~\ref{tab:main_revisit}). As shown by the stagewise trajectories in Fig.~\ref{fig:main}(a--d), this advantage emerges from the very first revisit and widens steadily: \method{} outperforms the strongest baseline, RSIAT, by $+4.1$~pp at the end of C100-R3, $+5.6$~pp on C100-R2, and $+7.1$~pp on fine-grained CUB-R3. Two complementary mechanisms drive this margin. First, our statistical memory evaluates all seen classes symmetrically without the recency bias that plagues continually updated linear heads when absent classes receive no gradients. Second, the shared pathway accumulates cross-group discriminative features across all visits, while on low-shot fine-grained streams (CUB-R3, 10 images per class per visit) the routed banks preserve the exact coordinate geometry of earlier species groups.

\noindent
\textbf{Heterogeneous domain expansion.}
On the 790-class seven-domain sequence, \method{} attains the highest \emph{Avg} ($89.5\%$, $+11.1$~pp over RSIAT) with a forgetting of only $0.9\%$ (RSIAT: $9.6\%$), while on the three-domain benchmarks it leads every cyclic permutation, with only $0.72$~pp between the best and the worst order (Table~\ref{tab:main_cross}). Fig.~\ref{fig:main}(d--g) illustrates both the cumulative trajectory across the seven domains and the final ranking: \method{} maintains an unbroken upper envelope at every stage. The gains exceed $11$~pp on CIFAR-10, CIFAR-100, TinyImageNet and the style-shifted ImageNet-R, and are largest on CIFAR-10 ($+29.5$~pp), whose ten classes are frequently swallowed by visually overlapping CIFAR-100 classes in methods that rely on hard domain routing (Fig.~\ref{fig:main}(e--g)).

\subsection{Why Two Pathways Are Structurally Necessary}
\label{sec:exp_paths}
All ablations and mechanism analyses (Sections~\ref{sec:exp_paths}--\ref{sec:exp_readout}) are run on the development split, disjoint from the fitting and calibration splits.

\begin{figure*}[t]
\centering
\includegraphics[width=\textwidth]{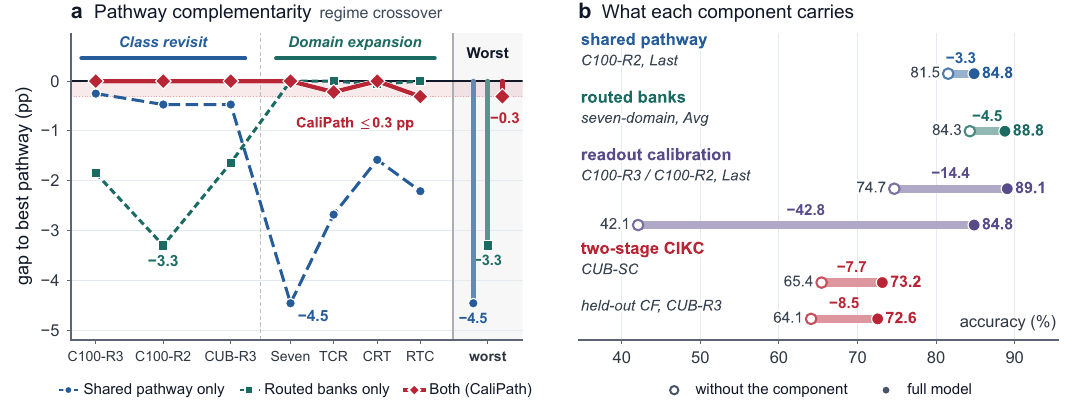}
\caption{Why two pathways, and what each component carries. (a) Gap to the best pathway on seven streams with only the shared pathway, only the routed banks, or both: each single pathway fails in one regime, while \method{} stays within $0.3$~pp everywhere (right: worst case). (b) Accuracy of the full model (filled) and without one component (open), each on the stream that stresses it. Development split.}
\label{fig:mechanism}
\end{figure*}

\begin{table}[t]
\centering
\footnotesize
\setlength{\tabcolsep}{1pt}
\caption{Two-stage CIKC (\%). (a) Readout stage off / on without confounding ($\Delta$ with $95\%$ interval). (b) Readout variants on CUB-SC. (c) Training-stage invariance on clean CUB-R3, seed 2026; three seeds, CF / flip: none $66.1\pm0.3$ / $30.8\pm0.2$, full space $70.5\pm0.6$ / $24.6\pm0.8$, KL in $\mathcal{S}_{\mathrm{obs}}$ $72.7\pm0.5$ / $22.8\pm0.3$, ours $71.8\pm0.7$ / $23.4\pm0.7$. CF: held-out counterfactual accuracy.}
\label{tab:cikc}
\begin{tabularx}{\linewidth}{lYYc}
\toprule
\multicolumn{4}{l}{\textbf{(a)} No confounding: readout stage off / on} \\
Stream & Off & On & $\Delta$ (95\% CI) \\
\midrule
C100-R3 & 88.9 & 89.1 & +0.13 {\scriptsize[$-$0.09, +0.34]} \\
C100-R2 & 84.7 & 84.8 & +0.19 {\scriptsize[$-$0.01, +0.39]} \\
Seven & 88.8 & 88.8 & $-$0.02 {\scriptsize[$-$0.05, +0.02]} \\
TCR & 93.5 & 93.5 & +0.02 {\scriptsize[$-$0.01, +0.05]} \\
CRT & 93.0 & 93.0 & +0.00 {\scriptsize[$-$0.02, +0.03]} \\
RTC & 92.8 & 92.7 & $-$0.05 {\scriptsize[$-$0.11, +0.00]} \\
CUB-R3 & 81.8 & 83.8 & +2.00 {\scriptsize[+0.59, +3.41]} \\
\midrule
\multicolumn{4}{l}{\textbf{(b)} Readout stage, CUB-SC} \\
Readout & Indep. $\uparrow$ & Rev. $\uparrow$ & Worst $\uparrow$ \\
\midrule
off & 69.7 & 66.4 & 65.4 \\
reliability fusion only & 70.0 & 66.4 & 65.5 \\
augmentation $+$ readout stage & \second{72.7} & \second{70.1} & \best{69.6} \\
\oursrow readout stage (ours) & \best{72.9} & \best{70.2} & \second{69.5} \\
\midrule
\multicolumn{4}{l}{\textbf{(c)} Training stage, clean CUB-R3} \\
Invariance loss & Clean $\uparrow$ & CF $\uparrow$ & Flip $\downarrow$ \\
\midrule
none & 83.1 & 65.8 & 31.0 \\
augmentation only & 83.1 & 66.0 & 30.8 \\
KL consistency, same scope & \second{83.8} & \second{72.3} & \second{23.1} \\
bank only, foreground-mask swap & \best{84.2} & 69.1 & 27.2 \\
full feature space & 83.2 & 70.1 & 25.5 \\
\oursrow inside $\mathcal{S}_{\mathrm{obs}}$ (ours) & \second{83.8} & \best{72.6} & \best{23.0} \\
\bottomrule
\end{tabularx}
\end{table}

\noindent
\textbf{Single pathways suffer regime-specific collapse; dual pathways minimize the worst-case gap.}
A central architectural thesis of \method{} is that continual recognition requires both cross-episode knowledge consolidation and drift-free subspace isolation, and that a calibrated readout can weight both without knowing the stream regime in advance. Fig.~\ref{fig:mechanism}(a) tests this thesis by measuring, on seven streams, the gap of each pathway configuration to the best one. The shared pathway alone stays within $0.5$~pp of the best on all three class-revisit streams, but falls $4.5$~pp behind on the seven-domain sequence and $1.6$--$2.7$~pp behind on the three-domain orders, because every new domain is learned in the parameters that hold the earlier ones. Routed banks alone lead or tie on every cross-domain stream, but fall $3.3$~pp behind on C100-R2, $1.9$~pp on C100-R3, and $1.6$~pp on CUB-R3, because isolated per-group banks never learn a boundary across groups. On the fine-grained CUB-R3 revisits the shared pathway is the stronger of the two, and adding the routed banks still raises accuracy by $0.5$~pp ($83.3\%$ to $83.8\%$). Each pathway alone thus has a weak spot in one of the two regimes, and only their combination is stable across both. Fusing both through the calibrated readout, \method{} is never more than $0.3$~pp behind the best configuration on any stream, cutting the worst-case gap by more than an order of magnitude (from $3.3$--$4.5$~pp to $0.3$~pp; Fig.~\ref{fig:mechanism}(a), right). Table~\ref{tab:ablation} lists the accuracies behind these gaps.

\noindent
\textbf{Class-set ownership guarantees zero inactive-bank drift.}
Routed banks eliminate representation drift only when each bank exclusively owns a fixed set of classes. Under class-set ownership, each bank is updated only in the stage that introduces its classes, and the parameters of every inactive bank stay unchanged at every stage of the seven-domain sequence ($\|\Delta\theta_b\|_2 = 0$, Eq.~\eqref{eq:inactive_invariance}). A learned similarity router does not keep this separation: in a control run over the first four stages of the same sequence, it rewrites Bank~0 in stages 3 and 4 until that bank holds 410 of the 510 classes seen so far, while Banks~2--6 stay unused.

\subsection{What Each Component Carries}
\label{sec:exp_attribution}

Each component of \method{} answers one kind of stress, and Fig.~\ref{fig:mechanism}(b) removes each one on the stream where that stress is present: the shared pathway on C100-R2, the routed banks on the seven-domain sequence, the readout calibration on \mbox{C100-R3} and C100-R2, and CIKC on CUB-SC and the held-out counterfactual family (Sections~\ref{sec:exp_paths}, \ref{sec:exp_cikc} and~\ref{sec:exp_readout}). Each is worth $3$ to $43$~pp on its own stress test, while keeping it costs at most $0.3$~pp where that stress is absent (Fig.~\ref{fig:mechanism}(a), Table~\ref{tab:cikc}(a)).

\begin{figure}[t]
\centering
\includegraphics[width=\columnwidth]{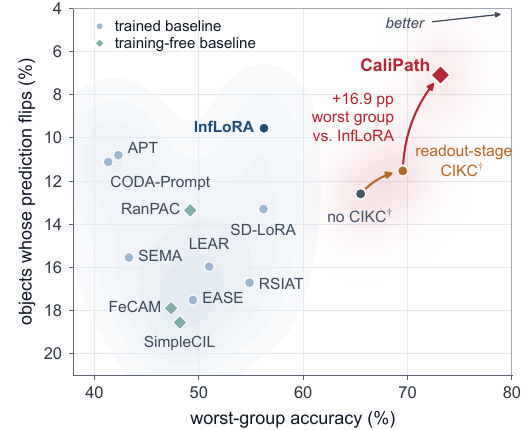}
\caption{CUB-SC. Worst-group accuracy against the share of objects whose prediction flips with the scene (lower is better, axis inverted). Light blue: trained baselines; light green: training-free baselines. The arrows follow \method{} from no CIKC, to the readout stage (both development split$^{\dagger}$), to both stages.}
\label{fig:cubsc}
\end{figure}

\begin{table}[t]
\centering
\footnotesize
\setlength{\tabcolsep}{1.5pt}
\caption{CUB-SC (\%): the background agrees with the class in $90\%$ of the training images. Indep./Rev.: independent / reversed backgrounds; Worst: the lower of the accuracies on preferred and on non-preferred backgrounds; Gap: their difference; Flip: objects whose prediction changes with the scene; $^{\dagger}$: development split.}
\label{tab:cubsc}
\begin{tabularx}{\linewidth}{lYYYYY}
\toprule
Method & Indep. $\uparrow$ & Rev. $\uparrow$ & Worst $\uparrow$ & Gap $\downarrow$ & Flip $\downarrow$ \\
\midrule
SimpleCIL~\cite{Revisiting} & 53.2 & 49.2 & 48.2 & 10.5 & 18.5 \\
RanPAC~\cite{Ranpac} & 52.6 & 49.8 & 49.2 & 7.5 & 13.4 \\
FeCAM~\cite{FeCAM} & 51.9 & 47.9 & 47.3 & 9.8 & 17.9 \\
CODA-Prompt~\cite{CODAPrompt} & 44.3 & 42.1 & 41.3 & 6.1 & 11.1 \\
InfLoRA~\cite{InfLoRA} & 58.3 & 56.8 & \second{56.2} & \second{4.1} & \second{9.6} \\
SD-LoRA~\cite{SDLoRA} & \second{59.4} & \second{56.9} & \second{56.2} & 6.8 & 13.3 \\
APT~\cite{APT} & 45.1 & 42.7 & 42.3 & 6.1 & 10.8 \\
RSIAT~\cite{RSIAT} & 59.2 & 55.6 & 54.9 & 9.6 & 16.7 \\
EASE~\cite{Zhou2024EASE} & 54.4 & 50.5 & 49.4 & 10.0 & 17.5 \\
SEMA~\cite{SEMA} & 47.3 & 44.2 & 43.3 & 8.1 & 15.5 \\
LEAR~\cite{LEAR} & 53.5 & 51.3 & 51.0 & 5.1 & 16.0 \\
\midrule
\method{} w/o training CIKC & 72.9$^{\dagger}$ & 70.2$^{\dagger}$ & 69.5$^{\dagger}$ & 7.0$^{\dagger}$ & 11.5$^{\dagger}$ \\
\oursrow \method{} (ours) & \best{74.6} & \best{73.3} & \best{73.2} & \best{3.2} & \best{7.1} \\
\bottomrule
\end{tabularx}
\end{table}

Where CIKC acts is visible in the errors it removes. We split the errors on clean CUB-R3 into errors that land in a wrong group and errors inside the right group. On held-out counterfactual views, the two CIKC stages cut wrong-group errors from $24.7\%$ to $17.6\%$, while errors inside the right group move only from $11.1\%$ to $9.8\%$: a changed background mostly sends a query to the wrong group, and that is precisely the error CIKC removes. On the original images both error types stay low, and accuracy rises from $82.2\%$ to $83.8\%$.

\subsection{Causal Invariant Knowledge Calibration (CIKC)}
\label{sec:exp_cikc}

\begin{figure}[t]
\centering
\includegraphics[width=\columnwidth]{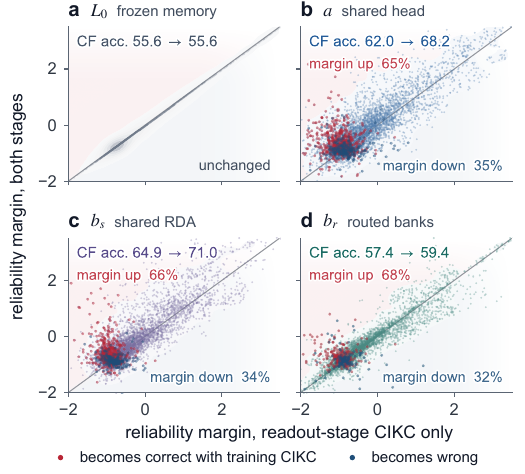}
\caption{Where training-stage CIKC acts, per readout head. Each point is one held-out counterfactual view ($850$ objects $\times$ $6$ views): the head's reliability margin (log-probability of the predicted class minus the best other class, normalized on the calibration split) with the readout stage only ($x$) and with both stages ($y$). Red / blue: views that become correct / wrong with the training stage.}
\label{fig:heads}
\end{figure}

\noindent
\textbf{Safe when nothing is confounded.}
The readout stage of CIKC stays switched on for every stream, so it must cost nothing where the background carries no spurious signal. Table~\ref{tab:cikc}(a) switches the readout stage off and on under the same fixed readout. On C100-R3, C100-R2, the seven-domain sequence, and the three orders of the three-domain sequence the change stays within $\pm0.2$~pp and every $95\%$ interval covers zero. On CUB-R3, where each species is photographed in its own habitat, the same switch adds $+2.0$~pp ($95\%$ interval $[+0.6, +3.4]$).

\noindent
\textbf{Effective when the background predicts the class.}
\mbox{CUB-SC} pairs each species with a preferred background in $90\%$ of the training images and tests on independent and reversed backgrounds (Table~\ref{tab:cubsc}). Every baseline ends with a worst-group accuracy between $41.3\%$ and $56.2\%$; \method{} reaches $73.2\%$, $+16.9$~pp above the strongest baseline (InfLoRA), with the smallest gap between preferred and reversed backgrounds ($3.2$~pp) and the fewest objects whose prediction flips with the scene ($7.1\%$, against $9.6\%$ for the best baseline). Fig.~\ref{fig:cubsc} shows how the two stages share this gain: on the development split the readout stage lifts the worst group from $65.5\%$ to $69.5\%$, and the training stage adds another $3.6$~pp while cutting the flips from $11.5\%$ to $6.8\%$; the figure ends at the test result.

\noindent
\textbf{The gain is not augmentation.}
Training on the same swapped views as plain data augmentation leaves the model where it was: on clean CUB-R3 the held-out counterfactual accuracy stays at $66.0\%$ ($65.8\%$ without any invariance loss) and the flips at $30.8\%$ (Table~\ref{tab:cikc}(c)). On CUB-SC, augmentation followed by the readout stage reaches the same worst group as the readout stage alone ($69.6\%$ against $69.5\%$; Table~\ref{tab:cikc}(b)), well below the $73.2\%$ of training-stage CIKC. What helps is the invariance constraint, not the extra views.

\noindent
\textbf{Why the constraint is confined to $\mathcal{S}_{\mathrm{obs}}$.}
Table~\ref{tab:cikc}(c) varies where and how the training-stage invariance is enforced. Enforcing it in the full feature space reaches $70.1\%$ held-out counterfactual accuracy ($70.5\pm0.6\%$ over three seeds); restricting it to the subspace $\mathcal{S}_{\mathrm{obs}}$ spanned by the observed class-mean differences, so that the class-discriminative coordinates must not move when the background changes, reaches $72.6\%$ and cuts the flips from $31.0\%$ to $23.0\%$, while clean accuracy rises from $83.1\%$ to $83.8\%$. A KL consistency term over the same scope reaches a similar $72.3\%$ ($72.7\pm0.5\%$ over three seeds, against $71.8\pm0.7\%$ for the projected penalty): the scope of the constraint matters more than the form of the loss.
Per head (Fig.~\ref{fig:heads}), $L_0$ is untouched, while about two thirds of the held-out views gain margin in each adapted head, lifting counterfactual accuracy to $68.2\%$ ($a$), $71.0\%$ ($b_s$) and $59.4\%$ ($b_r$) from $62.0$, $64.9$ and $57.4\%$.

\begin{figure*}[t]
\centering
\includegraphics[width=\textwidth]{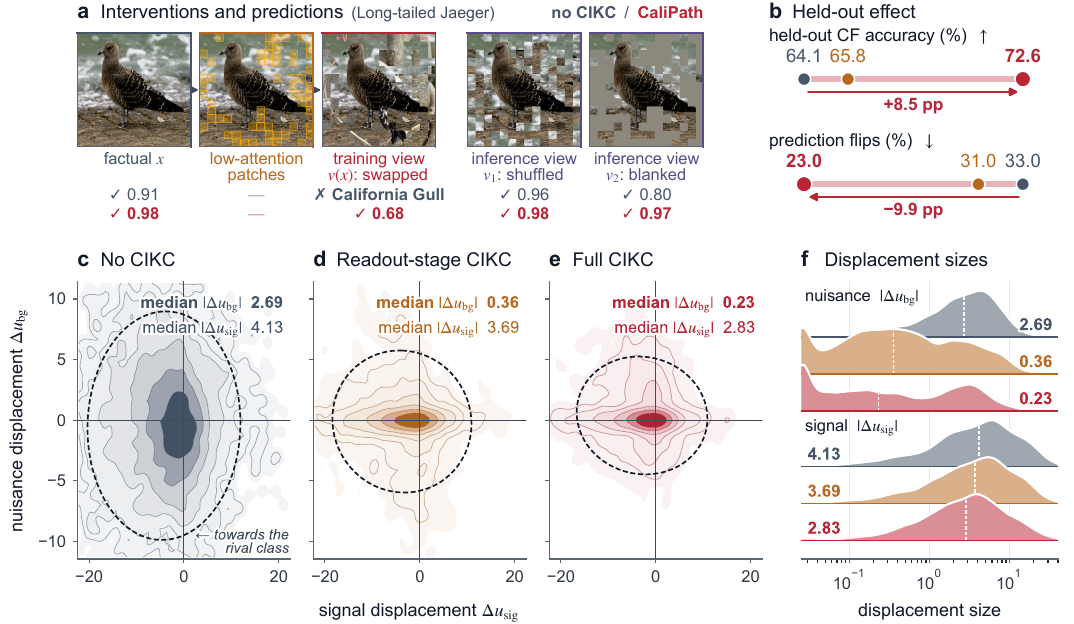}
\caption{CIKC at work. (a) An image $x$, its low-attention patches, the training view $v(x)$ with those patches swapped for another image's background, and the two single-image views used at inference, each with its top-1 prediction without CIKC and with \method{} ($\checkmark$: correct, with the probability of the true class; $\times$: the class chosen instead). (b) Accuracy and prediction flips on a held-out family of interventions, without CIKC (grey), with the readout stage (orange), and with both stages (red). (c--e) Displacement of counterfactual views in the readout coordinates $(u_{\mathrm{sig}}, u_{\mathrm{bg}})$ for the three states of (b); the dashed ellipse covers $90\%$ of the views. (f) Distribution of the displacement along each direction (dashed: median).}
\label{fig:cikc_visual}
\end{figure*}

\noindent
\textbf{An intervention family never seen in training.}
The training views replace the low-attention patches of an image with another image's background, with no segmentation mask (Fig.~\ref{fig:cikc_visual}(a)); evaluation uses a family of interventions that training never sees. On it, the readout stage raises counterfactual accuracy from $64.1\%$ to $65.8\%$, and both stages together to $72.6\%$ ($+8.5$~pp), while the flips fall from $33.0\%$ to $23.0\%$ (Fig.~\ref{fig:cikc_visual}(b)). The result does not hinge on the readout strength: for every $\lambda \in \{0.5, 2, 10, \infty\}$ the held-out accuracy with the readout stage stays between $72.4\%$ and $72.7\%$ ($71.6\%$ at $\lambda = 0$), and the value selected on the calibration split gives $72.6\%$. The training stage is similarly forgiving: halving or doubling the loss weight $\beta$ gives $70.3\%$ and $71.3\%$, and a ratio $\eta$ of $0.075$ or $0.30$ gives $72.2\%$ and $71.9\%$, against $72.6\%$ at the defaults.

\noindent
\textbf{The training stage transfers.}
Run on C100-R3 with the $\beta$ and $\eta$ fixed on CUB, training-stage CIKC raises the counterfactual accuracy under the same background swaps from $71.3\%$ to $77.0\%$ ($+5.7$~pp, object-level $95\%$ interval $[+4.9, +6.5]$) and cuts the flips from $25.5\%$ to $18.9\%$ ($7{,}000$ objects $\times$ $6$ views), while clean accuracy stays at $89.4\%$ against $89.1\%$.

\begin{figure*}[t]
\centering
\includegraphics[width=\textwidth]{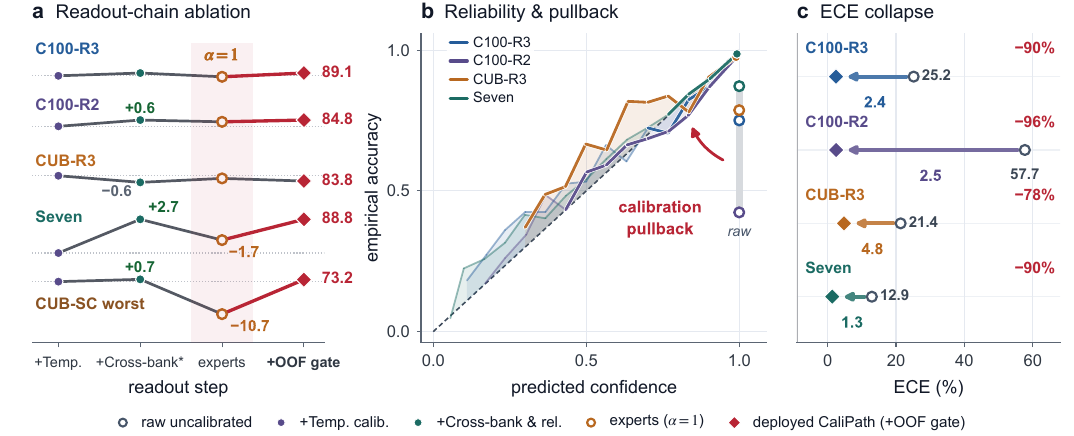}
\caption{Calibrated readout and probabilistic reliability across four streams. (a) Readout chain after temperature calibration, on the four streams and the CUB-SC worst group: cross-bank comparability with reliability fusion ($*$), the experts injected unguarded ($\alpha=1$, shaded), and the deployed out-of-fold gate (diamonds); the clean rows share a $4.3$~pp span. (b) Reliability diagram (bins with at least $20$ queries; band: $\pm 0.05$); open markers: raw fusion. (c) ECE of raw fusion (open) and of the calibrated readout (filled). Development split.}
\label{fig:readout}
\end{figure*}

\begin{figure*}[t]
\centering
\includegraphics[width=\textwidth]{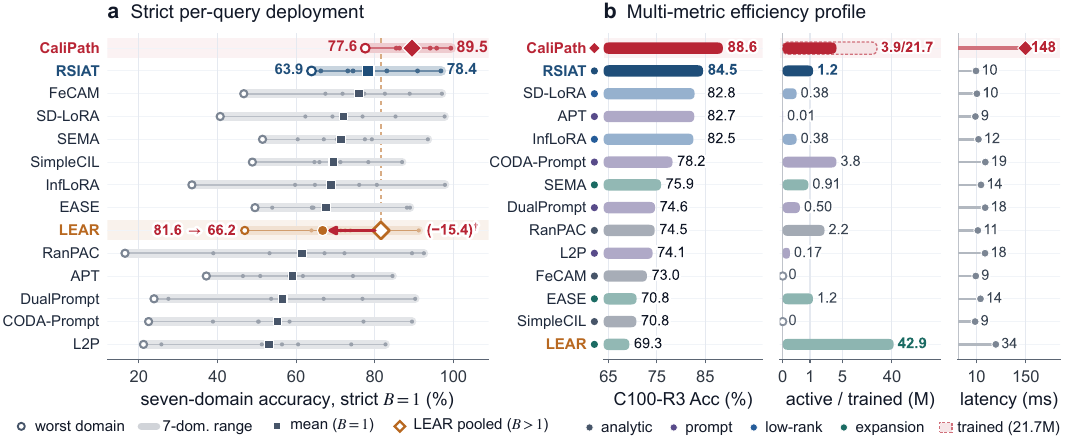}
\caption{Deployment protocol and multi-metric efficiency. (a) Seven-domain sequence, every query answered alone ($B=1$, no identifiers): per method, the capsule spans the seven domains (dots), with the worst domain (open ring) and the mean (filled marker). In the paired pooling control (development split$^{\dagger}$), LEAR reaches $81.6\%$ with test-batch pooling ($B>1$, open diamond) but $66.2\%$ per query; \method{} reaches $89.5\%$ (worst domain $77.6\%$). (b) C100-R3 accuracy (blue: strongest baseline), parameters added at inference beyond the 86M backbone (\method{}: $3.9$M active per query of $21.7$M trained, dashed), and latency per query ($B=1$, fp32, one RTX 3090; for \method{} it includes one backbone pass per routed bank).}
\label{fig:protocol}
\end{figure*}

\noindent
\textbf{Geometry of the effect.}
Because CIKC reshapes the Mahalanobis metric of the readout rather than the backbone, its effect can be read directly in the whitened readout coordinates: $u_{\mathrm{sig}}$ along the class signal, with negative values moving towards the rival class, and $u_{\mathrm{bg}}$ along the nuisance. Fig.~\ref{fig:cikc_visual}(c--f) plots, for all $5{,}100$ counterfactual views of the held-out family, how far each view moves from its factual image. Without CIKC the median nuisance displacement $|\Delta u_{\mathrm{bg}}|$ is $2.69$; the readout stage shrinks it to $0.36$ and both stages to $0.23$, a twelvefold contraction, while the signal displacement changes far less ($4.13 \rightarrow 3.69 \rightarrow 2.83$). The counterfactual views collapse onto the signal axis rather than spread along the nuisance.

\noindent
\textbf{The class signal is left exactly untouched.}
Proposition~\ref{prop:signal} predicts two exact invariants of the projected penalty: it puts no energy into the class-signal subspace, and it leaves the Fisher ratio along every signal direction unchanged for all $\lambda \ge 0$ (Eq.~\eqref{eq:fisher_preservation}). We check both on the shared pathway of CUB-R3. Without projection, $9.74$ units of the penalty fall inside the signal subspace and the Fisher ratio drops by $7.4\%$ at $\lambda = 1$; a projection that keeps $80\%$ of the signal energy still leaves $7.25$ units and a $5.6\%$ drop. With the full-rank projection both vanish to machine precision (below $10^{-15}$), and it also gives the best held-out counterfactual accuracy of the three ($66.2\%$, against $65.4\%$ and $65.5\%$). The same holds in every one of the 24 routed banks of CUB-R3 and the seven-domain sequence: the penalty energy left in the signal subspace and the Fisher ratio inside the nuisance subspace never exceed $7\times10^{-17}$, while the Fisher ratio inside the signal subspace ranges from $0.96$ to $62$.

\subsection{Calibrated Readout and Probabilistic Reliability}

\label{sec:exp_readout}

The readout of \method{} unifies predictions across a frozen base memory, a continually adapted shared pathway, and up to dozens of routed Gaussian banks whose raw log-determinant offsets differ across stages. Calibrating the head temperatures alone lifts C100-R3 from $74.7\%$ to $88.8\%$ and C100-R2 from $42.1\%$ to $84.3\%$ (Fig.~\ref{fig:mechanism}(b)): without it, banks fitted at different stages answer on different scales and the fusion collapses. Starting from this temperature-calibrated fusion, Fig.~\ref{fig:readout}(a) adds the remaining steps one at a time. Cross-bank comparability (the variant selected on the calibration split) adds a further $2.7$~pp on the seven-domain sequence, where seven banks must be compared, and up to $0.6$~pp on C100-R3 and C100-R2. Reliability fusion leaves clean accuracy unchanged, since its weight $\kappa$ is fixed to zero on streams without confounding; under background shifts it adds $0.3$~pp to the CUB-SC worst group and $0.4$~pp to held-out counterfactual accuracy on CUB-R3. Injecting the local experts unguarded ($\alpha=1$) costs up to $1.7$~pp on the clean streams and $10.7$~pp on the CUB-SC worst group. The out-of-fold gate admits expert refinements only when they raise out-of-fold accuracy without worsening its negative log-likelihood (Eq.~\eqref{eq:oof_gate}), selects $\alpha=0$ or $\alpha\le0.1$ on every stream, and returns the worst group to $73.2\%$.

Beyond top-1 accuracy, the readout produces calibrated posterior probabilities. Fig.~\ref{fig:readout}(b, c) shows the reliability curves and expected calibration error (ECE) across all four streams. Raw uncalibrated fusion places $98\%$--$100\%$ of queries at confidence~$\approx 1$ and is strongly over-confident, whereas the calibrated readout pulls those predictions back onto the diagonal over the full confidence range. The ECE falls from $25.2\%$ to $2.4\%$ on C100-R3, from $57.7\%$ to $2.5\%$ on C100-R2, from $21.4\%$ to $4.8\%$ on CUB-R3, and from $12.9\%$ to $1.3\%$ on the seven-domain sequence, a $78\%$--$96\%$ reduction. The steps of Fig.~\ref{fig:readout}(a) act on calibration as well: temperature calibration alone brings the ECE below $3\%$ on C100-R3, C100-R2 and the seven-domain sequence ($6.1\%$ on CUB-R3), cross-bank comparability lowers it to $1.3\%$--$5.0\%$, and unguarded experts would raise the seven-domain ECE from $1.3\%$ to $3.9\%$.

\subsection{Protocol Analysis: Strict Per-Query Inference}
\label{sec:exp_protocol}

Some expansion methods select an expert from statistics of a whole test batch. LEAR~\cite{LEAR} aggregates prototype distances across an entire single-domain test loader and routes every query of that loader to one expert, which leaks domain identity through the batch ($B>1$). Fig.~\ref{fig:protocol}(a) reports every method under the strict per-query protocol ($B=1$), with LEAR's batch-pooled result shown separately. Routed one query at a time, LEAR falls from $81.6\%$ to $66.2\%$ on the seven-domain sequence (paired control on the development split). \method{} answers each query alone by design and reaches $89.5\%$ on the test split, $11.1$~pp above the strongest per-query baseline (RSIAT) and above LEAR's batch-pooled result.

\subsection{Parameter and Computational Efficiency}
\label{sec:exp_efficiency}

All methods share the frozen ViT-B/16 backbone (86M parameters); the counts below exclude it and are measured on C100-R3. \method{} trains $21.7$M parameters over the stream ($4.6$M of them in the representation), of which $3.9$M take part in the forward pass of a query; the baselines add between $0$ (the training-free methods) and $42.9$M (LEAR) at inference (Fig.~\ref{fig:protocol}(b)). \method{} stores $1.4$~GB of statistics (class means and factorized covariances) besides its calibration memory. Of these, $0.96$~GB belong to the frozen memory $L_0$, which keeps per-class spectral factors of rank at most $n_c$ instead of dense covariances, and $0.25$~GB to the compacted routed banks. On CUB-R3, with experts and reliability views active, a query uses $35.2$M parameters and $245$~ms ($123$~ms without the views), and the readout needs $0.21$~GB.

\section{Conclusion and Limitations}
\label{sec:conclusion}

We presented \method{}, a continual learner that classifies every query alone, over all seen classes and without task, domain or group identifiers. A frozen statistical memory supplies a common reference, a continually shared pathway and isolated routed banks cover class revisits and domain expansion, and local experts refine predictions inside each group. Two-stage CIKC constrains only the class-signal coordinates during training and, after each episode, removes intervention-sensitive directions from the statistical classifiers; the probability-conserving readout then calibrates and fuses the memories without moving probability mass between groups. With thirteen pre-trained continual learners re-run under the same per-query protocol, \method{} is the most accurate on all seven streams and leads the 790-class seven-domain sequence by $11.1$~pp and the worst group of a background-confounded benchmark by $16.9$~pp.

CIKC uses background swaps as its interventions; nuisance factors that do not separate from the object in the image plane, such as viewpoint or illumination, call for intervention families of their own, while the held-out family already shows that the calibrated geometry carries beyond the training views. The statistical memory and the routed banks grow with the number of classes and groups ($1.4$~GB of statistics on \mbox{C100-R3}). Learning intervention families from data and compressing inactive banks are natural next steps.

\bibliographystyle{IEEEtran}
\bibliography{CaliPath}

\vfill

\end{document}